\documentclass[letterpaper,twocolumn,10pt]{article}
\ifdefined\XeTeXversion
  \usepackage{hyperref}
  
  \makeatletter
  \@namedef{ver@breakurl.sty}{2026/11/10 XeTeX compatibility}
  \makeatother
  \AddToHook{package/microtype/after}{\microtypesetup{spacing=false,kerning=false}}
\fi
\usepackage{usenix2019_v3}
\hypersetup{
  hidelinks,
  pdftitle={EVidRL: Efficient Long-Video Reinforcement Learning through Cross-Stage Execution Orchestration},
  pdfauthor={}
}
\usepackage{amsmath,amssymb}
\DeclareMathVersion{figurecm}
\SetSymbolFont{operators}{figurecm}{OT1}{cmr}{m}{n}
\SetSymbolFont{letters}{figurecm}{OML}{cmm}{m}{it}
\SetSymbolFont{symbols}{figurecm}{OMS}{cmsy}{m}{n}
\SetSymbolFont{largesymbols}{figurecm}{OMX}{cmex}{m}{n}
\SetMathAlphabet{\mathbf}{figurecm}{OT1}{cmr}{bx}{n}
\SetMathAlphabet{\mathit}{figurecm}{OT1}{cmr}{m}{it}
\SetMathAlphabet{\mathsf}{figurecm}{OT1}{cmss}{m}{n}
\SetMathAlphabet{\mathtt}{figurecm}{OT1}{cmtt}{m}{n}
\makeatletter
\@ifundefined{symbold}{}{\SetSymbolFont{bold}{figurecm}{OT1}{cmr}{bx}{n}}
\@ifundefined{symitalic}{}{\SetSymbolFont{italic}{figurecm}{OT1}{cmr}{m}{it}}
\makeatother

\DeclareSymbolFont{variablegreek}{OML}{cmm}{m}{it}
\SetSymbolFont{variablegreek}{bold}{OML}{cmm}{b}{it}
\DeclareMathSymbol{\theta}{\mathord}{variablegreek}{"12}
\DeclareMathSymbol{\phi}{\mathord}{variablegreek}{"1E}
\usepackage{graphicx}
\graphicspath{{figures/}}
\renewcommand{\topfraction}{0.9}
\renewcommand{\dbltopfraction}{0.9}
\renewcommand{\textfraction}{0.08}
\usepackage{booktabs,multirow,array,tabularx}
\usepackage{tikz}
\newcommand{\timingUpdate}[1]{#1}

\newcommand{\restoredDetail}[1]{#1}
\usetikzlibrary{arrows.meta,positioning,fit,calc}
\ifdefined\XeTeXversion
  \hypersetup{hypertexnames=false}
\fi

\newcolumntype{Y}{>{\raggedright\arraybackslash}X}
\title{EVidRL: Efficient Long-Video Reinforcement Learning \\ through Cross-Stage Execution Orchestration}
\author{
{\normalfont Fanzhe Yan\thanks{Contributed equally.}\hspace{0.35em}\textsuperscript{,}\thanks{\textit{This work was conducted during the author’s internship at KlingAI.}}\quad An Wang\footnotemark[1]\quad Hankun Dai\quad Ming Hu\quad Jiaqi Yu}\\[2pt]
{\normalfont Xuanyu Zheng\quad Kaiyu Jiang\quad Bin Wen\quad Lin Wang\thanks{Corresponding authors.}\quad Chengru Song\footnotemark[3]}\\[4pt]
{\normalfont KlingAI Research}
}
\date{}
\begin{document}
\maketitle

\begin{abstract}
Long-video reinforcement learning (RL) is essential for advancing the visual understanding capabilities of vision-language models in tasks such as movie comprehension and video question answering. However, group-based RL algorithms such as GRPO generate and optimize multiple trajectories sharing the same visual prompts, incurring substantial computational redundancy across execution stages. Existing systems lack a unified approach to reusing computation across training trajectories, execution engines, and inference replicas. In this paper, we present EVidRL, a redundancy-aware execution framework that coordinates computation reuse throughout the RL pipeline. To this end, EVidRL introduces three complementary techniques: distributed shared-prefix training tailored to compressed attention under context parallelism; cross-engine visual feature reuse between rollout and training; and prompt-affinity routing to improve visual feature and prefix KV cache reuse. Long-horizon evaluations on a 305B-scale DeepSeek-V4-Flash-Vision model across two distinct experimental configurations demonstrate that EVidRL achieves end-to-end speedups of $2.94\times$ and $2.90\times$, respectively, over a verl~0.9.1 baseline.
\end{abstract}

\section{Introduction}
\label{sec:intro}

Reinforcement learning (RL) has emerged as an important approach to improving the long-video understanding and reasoning capabilities of vision-language models (VLMs), particularly in tasks such as movie comprehension and video question answering~\cite{videor1,longrl}. However, training VLMs on long videos is computationally expensive, as visual contexts can span tens of thousands of tokens~\cite{longrl}. This cost is further amplified by group-based RL algorithms, such as Group Relative Policy Optimization (GRPO)~\cite{deepseekmath}, which generate and optimize multiple responses to the same prompt. The resulting trajectories share an identical, potentially lengthy visual context while differing in their generated responses, creating substantial opportunities for computation reuse.

Despite this inherent sharing, conventional RL systems execute much of the workload at the granularity of individual trajectories, leading to redundant computation throughout the RL pipeline. During training, both old-log-probability computation and actor updates repeatedly process the shared prompt across trajectories. Our measurements show that these two stages account for approximately three quarters of the end-to-end RL step time under conventional execution. Redundancy also extends across execution engines: the vision encoder and projector may repeatedly process the same video during rollout and training, even when their parameters remain frozen. Furthermore, distributing requests with shared prompts across inference replicas limits the reuse of cached visual features and prefix key-value (KV) states during rollout.

Existing systems primarily improve execution efficiency through distributed orchestration and resource management~\cite{hybridflow}. Although prior works have demonstrated the benefits of computation reuse in model training~\cite{treetraining,arealdta,dualkv,prefixflow} and serving~\cite{sglang,preble}, these efforts largely focus on reuse within individual execution stages. These techniques lack a unified approach to exploiting computation reuse across training trajectories, execution engines, and inference replicas. Jointly exploiting these reuse opportunities in large-scale long-video RL presents distinct systems challenges. In particular, compressed attention introduces branch-dependent computational dependencies that must be preserved across context-parallel ranks, while heterogeneous execution layouts complicate visual feature reuse across rollout and training. Moreover, rollout request placement affects not only cache locality during generation but also the extent of computation sharing during training. These challenges motivate a unified execution framework that coordinates computation reuse throughout the RL pipeline while preserving training semantics.

In this paper, we present \textbf{EVidRL}, a redundancy-aware execution framework that jointly exploits computation reuse throughout the long-video RL pipeline. Our key insight is that the group structure of RL exposes prompt-sharing relationships, providing a common basis for organizing computation reuse across otherwise distinct execution stages. EVidRL exploits these relationships while accounting for the distinct correctness and locality constraints of different reusable states: it shares compatible language-model computation across training trajectories, transfers frozen visual features across execution engines, and improves cache locality across rollout requests. Realizing this design requires addressing three key systems challenges in long-video RL.

\textbf{Distributed shared-prefix training.} Exploiting shared prefixes under compressed attention is challenging because token-level sharing does not necessarily imply identical compressed-attention dependencies. After trajectories diverge, their compressed entries and sparse-attention visibility may differ, even when they share a substantial portion of their input context. Moreover, context parallelism (CP) distributes the contributors and consumers of compressed states across devices, introducing additional cross-rank dependencies. Consequently, conventional tree-based attention masks alone are insufficient to capture the computational dependencies required by compressed attention. To address this challenge, EVidRL introduces \emph{distributed shared-prefix training (DST)}, which merges compatible token occurrences, constructs compressed entries and attention visibility according to branch-specific histories, and coordinates the exchange of required states across CP ranks. DST restores outputs to the logical order for loss computation and backpropagates from every trajectory's loss through the shared computation, preserving per-trajectory training semantics while eliminating redundant computation.

\textbf{Visual feature reuse across execution engines.} While DST reduces redundancy within language-model training, repeated visual encoding persists across rollout and training. Since the vision encoder and projector remain frozen in our workload, their outputs can be reused across execution stages. However, directly transferring these features is insufficient because rollout and training organize their inputs differently. In particular, rollout associates visual features with media objects, whereas shared-prefix merging and CP partitioning reorganize the consuming tokens and distribute them across training ranks. EVidRL introduces \emph{ViTreuse}, a cross-engine visual feature reuse mechanism that exports frozen visual features during rollout and preserves their feature-to-token correspondences across execution layout transformations. By propagating media identities and transforming feature-row mappings alongside the consuming tokens, ViTreuse enables each training rank to retrieve the visual features required by its local execution layout. Compatibility validation and fallback to recomputation ensure correct execution when reusable features are unavailable or incompatible.

\textbf{Prompt-affinity routing.} The effectiveness of serving-side caching depends not only on the availability of reusable computation but also on the placement of requests relative to cached states. Conventional request distribution can scatter trajectories sharing the same prompt across inference replicas, resulting in redundant visual encoding and prefix computation. EVidRL introduces \emph{prompt-affinity routing}, which exploits known prompt-sharing relationships to improve the locality of reusable states during rollout. It assigns requests sharing the same complete prompt to the same inference replica, while accounting for replica load when establishing new prompt-to-replica bindings. This approach improves opportunities for both visual feature and prefix KV cache reuse.

We implement EVidRL on top of verl~0.9.1~\cite{hybridflow} and evaluate it against a tuned baseline using DeepSeek-V4-Flash-Vision, a 305B-scale multimodal model. Across 120-step and 60-step RL runs under two experimental configurations, EVidRL achieves end-to-end speedups of $2.94\times$ and \timingUpdate{$2.90\times$} after a 10-step warm-up. Controlled training replays, request-trace analyses, and microbenchmarks further characterize the performance benefits of individual mechanisms.

This paper makes the following contributions:
\begin{itemize}
    \item \textbf{Distributed shared-prefix training.} DST preserves branch-dependent compression, sparse-attention visibility, and logical trajectory contributions while sharing computation across context-parallel ranks.

    \item \textbf{Visual reuse across execution layouts.} ViTreuse connects media-level frozen features to their consumers after prefix merging and context-parallel partitioning, enabling reuse across rollout and both training stages.

    \item \textbf{Prompt-affinity routing.} Prompt Affinity places requests sharing a complete prompt on the same inference replica to improve visual-feature and prefix-KV reuse, using load counters when assigning new prompts.

    \item \textbf{An integrated RL runtime and evaluation.} EVidRL integrates the three mechanisms into existing training and serving engines; online measurements and detailed experiments quantify its performance benefits and characterize the costs and limits of reuse.
\end{itemize}

\begin{figure*}[t]
    \centering
    \includegraphics[width=\textwidth]{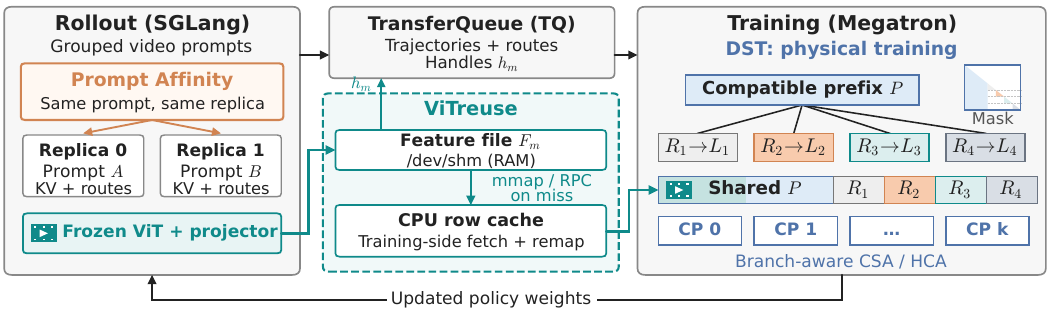}
    \caption{EVidRL coordinates reuse across rollout and training. Prompt Affinity colocates same-prompt requests for replica-local cache reuse; ViTreuse shares frozen visual features across engines; and DST merges compatible prefixes for context-parallel execution while preserving the losses of every response.}
    \label{fig:architecture}
\end{figure*}

\section{Background and Motivation}
\label{sec:background}

\subsection{Long-Video Reinforcement Learning}

Vision-language models (VLMs) typically consist of a vision encoder, a projector, and a language model. Video inputs are processed by the vision encoder and transformed into visual embeddings through the projector. These embeddings are combined with textual inputs to form the input sequence of the language model. Unlike text-only workloads, long-video understanding can involve tens of thousands of visual tokens~\cite{longrl}, substantially increasing the computational cost of both inference and training.

Group-based reinforcement learning algorithms, such as GRPO~\cite{deepseekmath}, improve model capabilities by generating multiple responses to each input prompt and optimizing the policy based on their relative rewards. Each resulting trajectory consists of a shared input prompt and an independently generated response. In long-video RL, these trajectories share visual context and textual instructions but differ in their responses.

Modern RL systems typically employ specialized inference and training engines to execute different stages of the RL pipeline~\cite{hybridflow}. A typical RL step in our setting consists of three major stages: (1) \emph{rollout}, which generates multiple responses for each prompt through visual encoding, language-model prefill, and autoregressive decoding; (2) \emph{old-log-probability computation}, which evaluates the trajectories under the old policy using the training engine; and (3) \emph{actor update}, which performs forward and backward computation to optimize the policy. Updated model parameters are synchronized with the rollout engine before the next RL step.

This group-based execution pattern exposes substantial opportunities for computation reuse, particularly when multiple trajectories share long visual contexts.

\subsection{Redundancy in Long-Video RL}

To understand the computational characteristics of long-video RL, we analyze the execution costs and sequence lengths of our training workload. Our measurements show that old-log-probability computation and actor update together account for approximately three quarters of the end-to-end RL step time under conventional execution. Furthermore, in a recorded online batch containing 64 video prompts with eight responses per prompt, prompt lengths range from 2,056 to 111,315 tokens, with a median of 28,382 tokens. In contrast, the median of the per-prompt mean response lengths is only 825 tokens. Every prompt is longer than all of its corresponding responses.

These measurements reveal a pronounced asymmetry between long shared prompts and short independent responses. Despite this inherent sharing, conventional RL systems largely organize computation around individual trajectories, execution engines, and inference replicas, resulting in redundant computation at three scopes, as illustrated in Figure~\ref{fig:architecture}.

\textbf{Redundancy across training trajectories.}
During old-log-probability computation and actor update, trajectories sharing the same prompt are typically processed as independent sequences. Although sequence packing reduces padding overhead, it does not eliminate repeated computation over shared prefixes. Consider a group of $G$ trajectories sharing a prompt of length $P$, with response lengths $\{L_i\}_{i=1}^{G}$. Independent execution processes $N_{\mathrm{independent}} = G \times P + \sum_{i=1}^{G}L_i$ token occurrences, whereas ideally sharing the common prompt reduces this number to $N_{\mathrm{shared}} = P + \sum_{i=1}^{G}L_i$. The resulting reduction in token occurrences is $(G-1)P$, which increases with both the prompt length and the group size. This redundancy is particularly pronounced in long-video RL, where the shared visual context often dominates the trajectory length.

\textbf{Redundancy across execution engines.}
The same video inputs are consumed by both rollout and training. Although these stages perform different language-model computations, they may independently execute the same vision encoder and projector to construct their visual inputs. In workloads where both modules remain frozen, their outputs are reusable as long as the input processing and feature representations remain compatible. Nevertheless, the separation between inference and training engines prevents these intermediate features from being naturally shared, resulting in repeated visual encoding across the RL pipeline.

\textbf{Redundancy across inference replicas.}
Modern inference engines employ visual feature caching and prefix KV caching to reduce repeated computation~\cite{sglang,vlcache}. However, these cached states are typically maintained locally within individual inference replicas. Requests originating from the same prompt may be distributed across different replicas, causing identical videos to be encoded repeatedly and shared prefixes to undergo redundant prefill computation. Unlike general-purpose inference serving, group-based RL exposes prompt-sharing relationships before dispatch, enabling request placement to improve cache locality.

\subsection{Challenges in Computation Reuse}

Exploiting these reuse opportunities in long-video RL presents distinct systems challenges arising from modern model architectures, heterogeneous execution layouts, and dependencies between rollout and training.

\textbf{Shared-prefix training under compressed attention.}
Existing shared-prefix training approaches execute common token histories once while preserving causal dependencies and training semantics for each trajectory~\cite{treetraining,arealdta,dualkv,prefixflow}. However, modern long-context models combine local attention windows, compressed representations, and sparse candidate selection~\cite{deepseekv4}. When trajectories diverge within a compression group, their resulting compressed entries may differ despite partially shared token histories. Each query must therefore select and access compressed entries consistent with its own causal history. Conventional tree-based attention masks alone are insufficient to capture these dependencies. CP complicates sharing: compressed entries' contributors and consumers may reside on different ranks. Shared-prefix training must preserve branch-dependent compression, cross-rank dependencies, and each trajectory's contribution to backward execution.

\textbf{Visual reuse across heterogeneous execution layouts.}
Although visual embedding caches avoid repeated encoding of media inputs~\cite{vlcache}, extending reuse across execution engines introduces additional challenges. Rollout associates visual features with media objects, whereas training consumes them at corresponding visual token positions. Shared-prefix merging and CP partitioning further transform these positions and redistribute their consumers across ranks. Transferring feature tensors alone is insufficient. Cross-engine reuse must preserve feature-to-token mappings across layouts, ensure feature compatibility, and manage feature lifetimes~\cite{longvila,epdserve}.

\textbf{Request locality beyond inference.}
Existing cache-aware scheduling approaches balance cache locality and load distribution during inference~\cite{preble}. While group-based RL explicitly exposes prompt-sharing relationships, colocating related requests may concentrate inference workloads. Moreover, in mixture-of-experts (MoE) models that replay expert assignments recorded during rollout, identical token prefixes may follow different computational histories. Such differences can prevent otherwise identical prefixes from sharing training computation. Request placement can thus affect rollout cache reuse and subsequent training computation sharing.

These challenges are closely interconnected: rollout request placement influences the computation-sharing opportunities available to training, while shared-prefix training transforms the execution layouts through which reusable visual features are consumed. This motivates a unified execution framework that coordinates computation reuse across training trajectories, execution engines, and inference replicas.

\section{System Overview}
\label{sec:overview}

EVidRL is a redundancy-aware execution framework that exploits the inherent prompt-sharing structure of long-video RL to coordinate computation reuse across training trajectories, execution engines, and inference replicas. As illustrated in Figure~\ref{fig:architecture}, EVidRL integrates three complementary mechanisms: distributed shared-prefix training (DST), visual feature reuse (ViTreuse), and prompt-affinity routing.

\paragraph{Design principle.}
EVidRL leverages prompt-sharing relationships while accounting for the distinct reuse constraints at different execution boundaries. During rollout, requests sharing the same prompt are colocated to improve cache locality. Across execution engines, frozen visual features are identified and transferred together with their associated metadata. During training, compatible token occurrences are merged into a shared computation graph that preserves causal dependencies and per-trajectory training semantics. These mechanisms exploit a common source of redundancy while respecting the locality, compatibility, and correctness requirements of different reusable states.

\paragraph{Execution workflow.}
At the beginning of each RL step, prompt-affinity routing assigns generation requests to inference replicas, improving opportunities for visual feature and prefix KV cache reuse. During generation, ViTreuse exports the outputs of the frozen vision encoder and projector, returning feature handles $H$ alongside the generated trajectories $B$. Both old-log-probability computation and actor update employ DST to organize compatible trajectories into compression-aware computation trees distributed across context-parallel ranks. ViTreuse adapts the exported visual features to the resulting training layouts, allowing both stages to consume reusable embeddings without repeated visual encoding. Old-log-probability computation restores outputs to their logical trajectory order, while actor update additionally computes the loss and performs backpropagation through the shared computation.

\paragraph{System integration.}
EVidRL integrates the three mechanisms without altering the underlying RL objective or optimization procedure. Visual feature reuse supports both shared-prefix and conventional training layouts, with fallback to visual encoding when compatible features are unavailable. Language-model states are independently constructed by the inference and training engines, preserving their respective execution semantics. EVidRL retains trajectory identity, loss normalization, and optimizer boundaries to preserve training semantics throughout the RL pipeline.

\section{EVidRL Design}
\label{sec:design}

\subsection{DST: Distributed Shared-Prefix Training}
\label{sec:graph}

DST executes compatible shared prefixes once while retaining each trajectory's outputs and training objective. It distinguishes a \emph{logical token occurrence} (a token in an original trajectory) from a \emph{physical row} (a shared token computation that can serve multiple logical occurrences). Below, we first introduce how DST compresses prefixes into a tree for path-aware attention, then describe how compressed attention executes across context-parallel ranks, and finally trace a concrete two-trajectory walkthrough.

\begin{figure}[!htb]
    \centering
\includegraphics[width=\columnwidth]{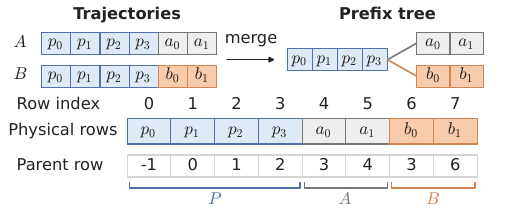}
\ \relax
    \caption{Shared-prefix layout: common prompt tokens occupy one set of physical rows, while parent-row indices preserve the ancestry of each response branch.}
    \label{fig:compression-paths}
\end{figure}

\paragraph{Prefix compression and path-aware attention.}
\label{sec:operators}
DST merges two token occurrences only when they share the same preceding history and execution state---namely, the same token, visual input, positional index, and recorded MoE expert assignment. Matching parent links enforce this compatibility recursively along the prefix, ensuring that every merged physical row produces the exact same computation as independent execution. DST flattens the resulting prefix tree depth-first into a compact physical-row array (Figure~\ref{fig:compression-paths}), retaining each row's \texttt{parent} link and a logical-to-physical mapping $\phi(i,t)$ from trajectory $i$'s token $t$ to its physical row.

Because flattened sibling branches can sit adjacent in memory, DST derives all attention dependencies from each query's ancestral path through the tree, masking sibling branches. For sliding-window attention, a query collects its recent ancestors by following \texttt{parent} links across branch boundaries; window-only layers use these ancestry-derived windows directly. For compressed attention, DST retains the model's compression operators~\cite{deepseekv4} and forms each group along a trajectory's ancestral path, identifying every \emph{compressed entry} by its group-ending row:
\begin{itemize}
    \item \emph{Compressed sparse attention (CSA)} uses ratio-four overlapping compression over four group members and the preceding four ancestral token states. A CSA query scores only completed entries along its own ancestral path, and its indexer selects a TopK subset for sparse attention alongside the local window.
    \item \emph{Heavily compressed attention (HCA)} applies ratio-128 non-overlapping compression along each ancestral path; each query attends to all completed entries on its path together with its local window.
\end{itemize}
Groups ending on shared prefix rows yield shared entries reused across branches, while groups ending after a fork yield distinct branch-specific entries. Path-local views present contiguous candidate ranges mapped back to shared physical entry IDs, avoiding redundant compression.

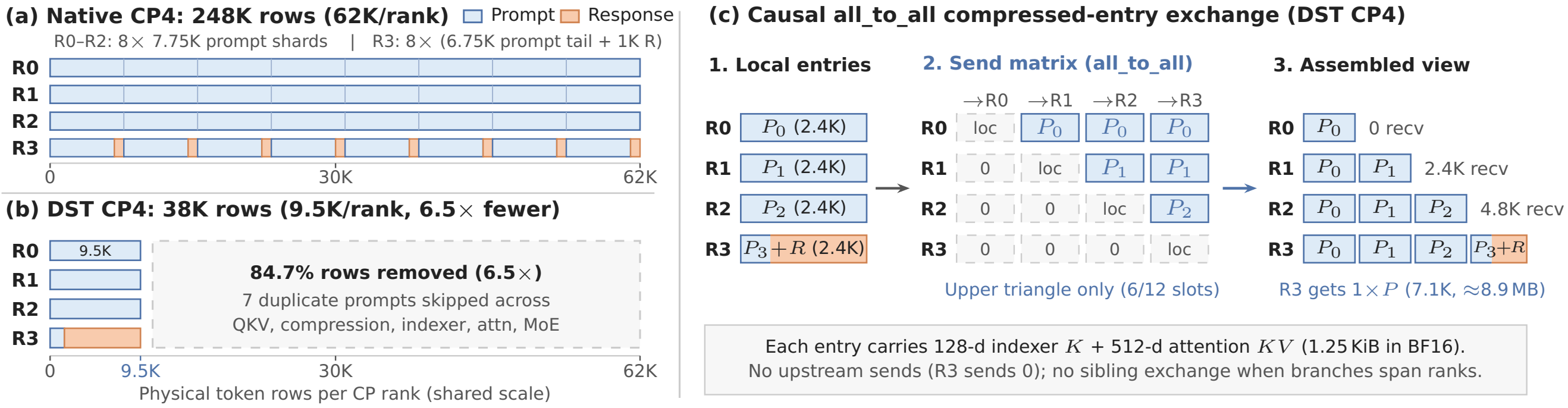
\begin{figure*}[t]
    \centering
\begingroup
\DeclareFontFamily{T1}{EVidRLFigureSans}{}
\DeclareFontShape{T1}{EVidRLFigureSans}{m}{n}{<-> s*[0.9] DejaVuSans-tlf-t1}{}
\DeclareFontShape{T1}{EVidRLFigureSans}{b}{n}{<-> s*[0.9] DejaVuSans-Bold-tlf-t1}{}
\DeclareFontShape{T1}{EVidRLFigureSans}{bx}{n}{<-> s*[0.9] DejaVuSans-Bold-tlf-t1}{}
\renewcommand{\sfdefault}{EVidRLFigureSans}
\renewcommand{\ttdefault}{DejaVuSansMono-TLF}
\fontencoding{T1}\sffamily
\mathversion{figurecm}

\begin{tikzpicture}[x=1cm,y=.9cm,font=\sffamily\fontsize{7.0}{8.2}\selectfont,
  cpText/.style={align=left,inner sep=1pt,text=cpInk},
  cpCenter/.style={align=center,inner sep=1pt,text=cpInk},
  cpSmall/.style={align=left,inner sep=1pt,text=cpInk,font=\sffamily\fontsize{6.3}{7.4}\selectfont},
  cpTiny/.style={align=center,inner sep=1pt,text=cpInk,font=\sffamily\fontsize{5.9}{7.0}\selectfont},
  cpHead/.style={align=left,inner sep=1pt,text=cpInk,font=\sffamily\bfseries\fontsize{7.4}{8.5}\selectfont},
  cpAxis/.style={align=center,inner sep=1pt,text=cpMuted,font=\sffamily\fontsize{6.2}{7.1}\selectfont}]
\definecolor{cpInk}{HTML}{222222}
\definecolor{cpMuted}{HTML}{555555}
\definecolor{cpBlue}{HTML}{4F73A9}
\definecolor{cpBlueFill}{HTML}{DEEBF7}
\definecolor{cpOrange}{HTML}{D18452}
\definecolor{cpOrangeFill}{HTML}{F8CBAD}
\definecolor{cpGhost}{HTML}{F7F7F7}
\definecolor{cpRule}{HTML}{CCCCCC}

\path[use as bounding box] (0,0.0) rectangle (17.05,5.00);

\filldraw[fill=cpBlueFill,draw=cpBlue,line width=.55pt] (5.16,4.76) rectangle ++(.20,.15);
\node[cpSmall,anchor=west] at (5.42,4.835) {Prompt};
\filldraw[fill=cpOrangeFill,draw=cpOrange,line width=.55pt] (6.24,4.76) rectangle ++(.20,.15);
\node[cpSmall,anchor=west] at (6.50,4.835) {Response};

\node[cpHead,anchor=west] at (.02,4.835) {(a) Native CP4: 248K rows (62K/rank)};
\node[cpAxis,anchor=west,font=\sffamily\fontsize{5.9}{6.9}\selectfont] at (0.56,4.51) {R0--R2: 8$\times$ 7.75K prompt shards \quad|\quad R3: 8$\times$ (6.75K prompt tail + 1K R)};

\foreach \i/\y in {0/4.20,1/3.87,2/3.54,3/3.21}{
  \node[cpSmall,font=\sffamily\bfseries\fontsize{6.6}{7.5}\selectfont,anchor=east] at (.48,\y) {R\i};
  \ifnum\i<3
    \filldraw[fill=cpBlueFill,draw=cpBlue,line width=.5pt] (0.56,\y-.11) rectangle ++(6.56,.22);
    \foreach \k in {1,...,7}{
      \pgfmathsetmacro{\sx}{0.56 + \k*0.82}
      \draw[draw=cpBlue!55,line width=.35pt] (\sx,\y-.11) -- (\sx,\y+.11);
    }
  \else
    \foreach \k in {0,...,7}{
      \pgfmathsetmacro{\sx}{0.56 + \k*0.82}
      \filldraw[fill=cpBlueFill,draw=cpBlue,line width=.45pt] (\sx,\y-.11) rectangle ++(0.7142,.22);
      \filldraw[fill=cpOrangeFill,draw=cpOrange,line width=.45pt] (\sx+0.7142,\y-.11) rectangle ++(0.1058,.22);
    }
  \fi
}

\draw[draw=cpRule,line width=.45pt] (0.56,3.02) -- (7.12,3.02);
\foreach \x/\lab in {0.56/0, 3.734/30K, 7.12/62K}{
  \draw[draw=cpMuted,line width=.45pt] (\x,3.02) -- (\x,2.96);
  \node[cpAxis] at (\x,2.85) {\lab};
}

\draw[draw=cpRule,line width=.5pt] (.02,2.65) -- (7.28,2.65);

\node[cpHead,anchor=west] at (.02,2.44) {(b) DST CP4: 38K rows (9.5K/rank, 6.5$\times$ fewer)};

\foreach \i/\y in {0/1.94,1/1.58,2/1.22,3/0.86}{
  \node[cpSmall,font=\sffamily\bfseries\fontsize{6.6}{7.5}\selectfont,anchor=east] at (.48,\y) {R\i};
  \ifnum\i<3
    \filldraw[fill=cpBlueFill,draw=cpBlue,line width=.5pt] (0.56,\y-.12) rectangle ++(1.005,.24);
  \else
    \filldraw[fill=cpBlueFill,draw=cpBlue,line width=.5pt] (0.56,\y-.12) rectangle ++(0.159,.24);
    \filldraw[fill=cpOrangeFill,draw=cpOrange,line width=.5pt] (0.719,\y-.12) rectangle ++(0.846,.24);
  \fi
}
\node[cpSmall,text=cpInk] at (1.062,1.94) {\tiny 9.5K};

\filldraw[fill=cpGhost,draw=cpRule,dashed,line width=.6pt] (1.70,0.74) rectangle (7.12,2.06);
\node[cpCenter,font=\sffamily\bfseries\fontsize{6.5}{7.6}\selectfont,text=cpInk] at (4.41,1.66)
  {84.7\% rows removed (6.5$\times$)};
\node[cpCenter,font=\sffamily\fontsize{6.1}{7.6}\selectfont,text=cpMuted] at (4.41,1.16)
  {7 duplicate prompts skipped across\\QKV, compression, indexer, attn, MoE};

\draw[draw=cpRule,line width=.45pt] (0.56,0.64) -- (7.12,0.64);
\foreach \x/\lab/\col in {0.56/0/cpMuted, 1.565/9.5K/cpBlue, 3.734/30K/cpMuted, 7.12/62K/cpMuted}{
  \draw[draw=\col,line width=.45pt] (\x,0.64) -- (\x,0.58);
  \node[cpAxis,text=\col] at (\x,0.46) {\lab};
}
\node[cpAxis] at (3.84,0.16) {Physical token rows per CP rank (shared scale)};

\draw[draw=cpRule,line width=.6pt] (7.56,0.12) -- (7.56,4.90);

\node[cpHead,anchor=west] at (7.84,4.835) {(c) Causal all\_to\_all compressed-entry exchange (DST CP4)};

\node[cpSmall,font=\sffamily\bfseries\fontsize{6.6}{7.6}\selectfont,anchor=west] at (7.84,4.24) {1.\ Local entries};
\node[cpSmall,font=\sffamily\bfseries\fontsize{6.6}{7.6}\selectfont,text=cpBlue,anchor=west] at (10.22,4.24) {2.\ Send matrix (all\_to\_all)};
\node[cpSmall,font=\sffamily\bfseries\fontsize{6.6}{7.6}\selectfont,anchor=west] at (14.12,4.24) {3.\ Assembled view};

\foreach \i/\y/\lab in {0/3.46/{$P_0$ (2.4K)},1/2.96/{$P_1$ (2.4K)},2/2.46/{$P_2$ (2.4K)},3/1.96/{$P_3\!+\!R$ (2.4K)}}{
  \node[cpSmall,font=\sffamily\bfseries\fontsize{6.4}{7.3}\selectfont,anchor=east] at (8.18,\y) {R\i};
  \ifnum\i<3
    \filldraw[fill=cpBlueFill,draw=cpBlue,line width=.5pt] (8.24,\y-.17) rectangle ++(1.40,.34);
  \else
    \fill[cpBlueFill] (8.24,\y-.17) rectangle ++(0.33,.34);
    \fill[cpOrangeFill] (8.57,\y-.17) rectangle ++(1.07,.34);
    \draw[draw=cpBlue,line width=.5pt] (8.57,\y+.17) -- (8.24,\y+.17) -- (8.24,\y-.17) -- (8.57,\y-.17);
    \draw[draw=cpOrange,line width=.5pt] (8.57,\y+.17) -- (9.64,\y+.17) -- (9.64,\y-.17) -- (8.57,\y-.17);
  \fi
  \node[cpTiny,font=\sffamily\fontsize{6.2}{7.2}\selectfont] at (8.94,\y) {\lab};
}

\draw[-{Stealth[length=1.4mm]},draw=cpMuted,line width=.8pt] (9.74,2.71) -- (10.12,2.71);

\foreach \j in {0,1,2,3}{
  \pgfmathsetmacro{\cx}{10.64 + \j*0.72 + 0.32}
  \node[cpAxis] at (\cx,3.80) {$\to$R\j};
}
\foreach \i/\y/\pname in {0/3.46/$P_0$,1/2.96/$P_1$,2/2.46/$P_2$,3/1.96/}{
  \node[cpSmall,font=\sffamily\bfseries\fontsize{6.4}{7.3}\selectfont,anchor=east] at (10.58,\y) {R\i};
  \foreach \j in {0,1,2,3}{
    \pgfmathsetmacro{\cx}{10.64 + \j*0.72}
    \ifnum\j>\i
      \filldraw[fill=cpBlueFill,draw=cpBlue,line width=.5pt] (\cx,\y-.17) rectangle ++(0.64,.34);
      \node[cpTiny,text=cpBlue,font=\sffamily\fontsize{6.8}{7.8}\selectfont] at (\cx+0.32,\y) {\pname};
    \else
      \filldraw[fill=cpGhost,draw=cpRule,dashed,line width=.45pt] (\cx,\y-.17) rectangle ++(0.64,.34);
      \ifnum\j=\i
        \node[cpTiny,text=cpMuted] at (\cx+0.32,\y) {loc};
      \else
        \node[cpTiny,text=cpMuted] at (\cx+0.32,\y) {0};
      \fi
    \fi
  }
}
\node[cpAxis,text=cpBlue] at (12.04,1.44) {Upper triangle only (6/12 slots)};

\draw[-{Stealth[length=1.4mm]},draw=cpBlue,line width=.85pt] (13.60,2.71) -- (13.98,2.71);

\foreach \i/\y/\nblue/\hasr/\note in {
  0/3.46/1/0/{0 recv},
  1/2.96/2/0/{2.4K recv},
  2/2.46/3/0/{4.8K recv},
  3/1.96/3/1/{}
}{
  \node[cpSmall,font=\sffamily\bfseries\fontsize{6.4}{7.3}\selectfont,anchor=east] at (14.44,\y) {R\i};
  \foreach \j in {0,1,2}{
    \ifnum\j<\nblue
      \pgfmathsetmacro{\sx}{14.50 + \j*0.62}
      \filldraw[fill=cpBlueFill,draw=cpBlue,line width=.5pt] (\sx,\y-.17) rectangle ++(0.57,.34);
      \node[cpTiny,font=\sffamily\fontsize{6.5}{7.5}\selectfont] at (\sx+0.285,\y) {$P_\j$};
    \fi
  }
  \ifnum\hasr=1
    \fill[cpBlueFill] (16.36,\y-.17) rectangle ++(0.23,.34);
    \fill[cpOrangeFill] (16.59,\y-.17) rectangle ++(0.39,.34);
    \draw[draw=cpBlue,line width=.5pt] (16.59,\y+.17) -- (16.36,\y+.17) -- (16.36,\y-.17) -- (16.59,\y-.17);
    \draw[draw=cpOrange,line width=.5pt] (16.59,\y+.17) -- (16.98,\y+.17) -- (16.98,\y-.17) -- (16.59,\y-.17);
    \node[cpTiny,font=\sffamily\fontsize{5.1}{5.9}\selectfont] at (16.67,\y) {$P_3\mkern-2mu{+}\mkern-2mu R$};
  \else
    \pgfmathsetmacro{\nx}{14.50 + \nblue*0.62 + 0.06}
    \node[cpSmall,text=cpMuted,anchor=west] at (\nx,\y) {\note};
  \fi
}
\node[cpAxis,text=cpBlue] at (15.71,1.44) {R3 gets 1$\times P$ (7.1K, $\approx$8.9\,MB)};

\filldraw[fill=cpGhost,draw=cpRule,line width=.45pt] (7.84,0.16) rectangle (16.98,1.02);
\node[cpCenter,font=\sffamily\fontsize{6.3}{7.8}\selectfont,text=cpInk] at (12.41,0.59)
  {Each entry carries 128-d indexer $K$ + 512-d attention $KV$ (1.25\,KiB in BF16).\\
  \textcolor{cpMuted}{No upstream sends (R3 sends 0); no sibling exchange when branches span ranks.}};
\end{tikzpicture}
\endgroup
\ \relax
    \caption{For one 30K-token prompt with eight 1K-token responses under CP4 (CSA ratio 4), DST reduces physical rows by $6.5\times$ (a--b) and exchanges compressed entries via a causal \texttt{all\_to\_all} (c). Shared-prefix storage removes seven redundant prompt copies, and causal \texttt{all\_to\_all} delivers only one prefix copy downstream (7.1K entries, $\approx$8.9\,MB to R3).}
    \label{fig:dst-cp-cost}
\end{figure*}

After the backbone layers, a differentiable gather restores each logical trajectory via $Y_i[t]=O[\phi(i,t)]$ from physical-row outputs $O$, preserving each trajectory's action mask, advantages, and GSPO normalization~\cite{gspo}. During backward execution, gradients from all branches mapped to a shared physical row accumulate onto that row, preserving per-trajectory training semantics while executing shared prefix computation once. \restoredDetail{Response losses drive backpropagation through shared prompt computation even without direct prompt-token supervision.} Our implementation supports the static execution path of DeepSeek-V4-Flash-Vision with a frozen indexer and recorded expert routing.

\paragraph{Compressed attention under context parallelism.}
\label{sec:distributed}
DST partitions padded physical rows into contiguous ranges across context-parallel (CP) ranks and assigns each compressed entry to the rank owning its group-ending row. Because a branch's ancestral entries can reside on nonadjacent upstream ranks while intervening ranks hold sibling branches, DST uses a deduplicated causal \texttt{all\_to\_all} communication plan derived from tree ancestry and entry visibility (reused across structurally compatible layers, with empty partitions participating in the same collectives). After exchanging the boundary token states required for local sliding windows and cross-rank compression groups, each rank computes its owned compressed entries and runs this causal \texttt{all\_to\_all} to deliver all structurally eligible entries from their owners to downstream ranks before CSA sparse selection and attention. Backward execution reverses these exchanges, aggregating entry gradients at their owning ranks for compressor backward and returning contributor gradients to the corresponding row owners.

Figure~\ref{fig:dst-cp-cost} illustrates DST's row reduction and causal \texttt{all\_to\_all} exchange for one 30K-token visual prompt with eight 1K-token responses under CP4 and ratio-four CSA compression. Under per-sequence CP4 sharding without prefix sharing (Figure~\ref{fig:dst-cp-cost}(a)), each of the eight trajectories spans all four ranks, yielding 248K physical rows (62K per rank) with eight separate prompt copies. With DST (Figure~\ref{fig:dst-cp-cost}(b)), merging the shared prompt reduces the batch to 38K rows (9.5K per rank)---a $6.5\times$ reduction across projections, compression, indexer scoring, attention, and MoE layers. Figure~\ref{fig:dst-cp-cost}(c) details the causal \texttt{all\_to\_all} exchange: only the six upper-triangular slots carry data, so rank~0 receives zero entries, rank~3 sends zero, and rank~3 receives one shared prompt copy (7.1K entries, $\approx$8.9\,MB in BF16; 14.3K entries exchanged across all four ranks). Although later ranks see more entries within one tree, payloads remain small, CSA's fixed TopK bounds per-query attention cost, and multi-prompt packing amortizes imbalance.

\paragraph{Walkthrough example.}
Consider a minimal two-trajectory example (A and B, each with five shared prompt tokens and five response tokens) under a four-token window, ratio-four CSA compression, and CP4. Merging the shared prefix compresses 20 logical tokens into 15 physical rows---shared $r_0,\ldots,r_4$, branch A's $r_5,\ldots,r_9$, and branch B's $r_{10},\ldots,r_{14}$---padded with $r_{15}$ into four contiguous CP4 ranges $[0,3]$, $[4,7]$, $[8,11]$, and $[12,15]$. Although A's rows lie between $r_4$ and $r_{10}$ in storage, $\operatorname{parent}(r_{10})=r_4$ recovers B's four-token window $W_4(r_{10})=(r_2,r_3,r_4,r_{10})$. Following parent links yields one shared entry $E_0$ (rows $r_0,\ldots,r_3$, owned by rank~0) and two branch entries $E_{1A}$ (rows $r_4,r_5,r_6,r_7$, rank~1) and $E_{1B}$ (rows $r_4,r_{10},r_{11},r_{12}$, rank~3), where both second groups additionally read $r_0,\ldots,r_3$ for overlapping compression. Through the causal \texttt{all\_to\_all}, rank~3 receives $E_0$ directly from nonadjacent rank~0, giving B's final token $r_{14}$ the branch-isolated candidate set $\{E_0,E_{1B}\}$ before TopK (excluding $E_{1A}$). Differentiable gather restores A ($[0,\ldots,9]$) and B ($[0,\ldots,4,10,\ldots,14]$); backward execution sums both branches' contributions on rows $r_0,\ldots,r_4$ at ranks~0 and~1.

\subsection{ViTreuse: Cross-Engine Visual Feature Reuse}
\label{sec:vision}

\begin{figure}[!htb]
    \centering
\begingroup
\DeclareFontFamily{T1}{EVidRLFigureSans}{}
\DeclareFontShape{T1}{EVidRLFigureSans}{m}{n}{<-> s*[0.9] DejaVuSans-tlf-t1}{}
\DeclareFontShape{T1}{EVidRLFigureSans}{b}{n}{<-> s*[0.9] DejaVuSans-Bold-tlf-t1}{}
\DeclareFontShape{T1}{EVidRLFigureSans}{bx}{n}{<-> s*[0.9] DejaVuSans-Bold-tlf-t1}{}
\renewcommand{\sfdefault}{EVidRLFigureSans}
\renewcommand{\ttdefault}{DejaVuSansMono-TLF}
\fontencoding{T1}\sffamily
\mathversion{figurecm}

\begin{tikzpicture}[x=1cm,y=.6885cm,
 font=\sffamily\fontsize{8}{9.4}\selectfont,
 txt/.style={align=center,inner sep=1pt,text=ink},
 small/.style={txt,font=\sffamily\fontsize{7}{8.2}\selectfont},
 head/.style={txt,font=\sffamily\bfseries\fontsize{8.4}{9.5}\selectfont},
 box/.style={line width=.65pt,align=center,inner sep=3pt},
 data/.style={-{Stealth[length=1.5mm]},line width=.85pt,draw=blue},
 meta/.style={-{Stealth[length=1.4mm]},line width=.7pt,dashed,draw=ink!65}]
\definecolor{ink}{HTML}{222222}
\definecolor{blue}{HTML}{4F73A9}
\definecolor{orange}{HTML}{D18452}
\definecolor{afill}{HTML}{DEEBF7}
\definecolor{bfill}{HTML}{F8CBAD}
\definecolor{gray}{HTML}{EAEAEA}
\definecolor{panel}{HTML}{F7F7F7}
\definecolor{module}{HTML}{555555}
\definecolor{modulefill}{HTML}{EFEFEF}

\path[use as bounding box] (0,0) rectangle (8.35,8.65);

\draw[rounded corners=3pt,fill=panel,draw=ink!18,line width=.55pt]
 (0,7.10) rectangle (8.35,8.62);
\node[head,anchor=west] at (.25,8.34) {Rollout};
\node[box,draw=module,fill=modulefill,minimum width=3.4cm,minimum height=.47cm]
 (enc) at (2.15,7.62) {Frozen ViT + projector};
\node[box,draw=ink!55,fill=white,minimum width=3.4cm,minimum height=.47cm]
 (gen) at (6.34,7.62) {LLM generation};
\draw[data,draw=module] (enc.east)--(gen.west);

\draw[data,draw=module] (enc.south)--(2.15,6.68) node[midway,left=3pt,small] {export};
\draw[meta] (gen.south)--(6.34,6.68) node[midway,right=3pt,small] {trajectories};

\draw[fill=white,draw=module,line width=.65pt]
 (.25,4.78)--(4.05,4.78)--(4.05,6.42)--(3.79,6.68)--(.25,6.68)--cycle;
\fill[modulefill] (3.79,6.68)--(3.79,6.42)--(4.05,6.42)--cycle;
\draw[module,line width=.55pt] (3.79,6.68)--(3.79,6.42)--(4.05,6.42);
\node[head] at (2.10,6.42) {Source feature rows};
\node[txt,text=blue] at (.63,5.95) {$F_A$};
\node[txt,text=orange] at (.63,5.43) {$F_B$};
\foreach \i in {0,...,5}{
 \pgfmathsetmacro{\xx}{1.15+.46*\i}
 \filldraw[fill=afill,draw=blue!80,line width=.4pt] (\xx-.20,5.75) rectangle (\xx+.20,6.15);
 \node[txt] at (\xx,5.95) {$A_\i$};
}
\foreach \i in {0,...,3}{
 \pgfmathsetmacro{\xx}{1.15+.46*\i}
 \filldraw[fill=bfill,draw=orange!80,line width=.4pt] (\xx-.20,5.23) rectangle (\xx+.20,5.63);
 \node[txt] at (\xx,5.43) {$B_\i$};
}
\node[small] at (2.12,4.93) {\texttt{/dev/shm} (RAM)};

\draw[box,draw=ink!55,fill=white] (4.64,4.78) rectangle (8.04,6.68);
\node[head] at (6.34,6.42) {TransferQueue (TQ)};
\foreach \yy/\video/\fillcol/\col in {5.95/A/afill/blue,5.43/B/bfill/orange}{
 \filldraw[fill=gray,draw=ink!40,line width=.4pt] (4.88,\yy-.20) rectangle (6.30,\yy+.20);
 \node[small] at (5.59,\yy) {prompt $\video$};
 \draw[ink!40,line width=.4pt] (6.30,\yy-.20) rectangle (6.83,\yy+.20);
 \node[small] at (6.565,\yy) {$y_\video$};
 \filldraw[fill=\fillcol,draw=\col,line width=.4pt] (7.00,\yy-.20) rectangle (7.73,\yy+.20);
 \node[small] at (7.365,\yy) {$h_\video$};
}
\node[small] at (6.34,4.93) {Trajectories + handles};
\draw[meta] (4.05,5.96)--(4.64,5.96);

\draw[rounded corners=3pt,fill=panel,draw=ink!18,line width=.55pt]
 (0,.05) rectangle (8.35,4.15);

\draw[meta] (6.34,4.78)--(6.34,4.17)
 node[midway,right=3pt,small] {DST + CP};
\node[small] at (1.13,4.46) {mmap/RPC (miss)};

\foreach \xx in {1.155,3.205,5.255,7.305}{
 \draw[rounded corners=2pt,dash pattern=on 2pt off 2pt,draw=ink!40,line width=.55pt]
 (\xx-.945,.57) rectangle (\xx+.945,3.68);
}

\draw[-{Stealth[length=1.3mm]},blue,line width=.75pt]
 (.25,5.95)--(.08,5.95)--(.08,1.28)--(.255,1.28);
\draw[-{Stealth[length=1.3mm]},blue,line width=.75pt]
 (2.18,4.78)--(2.18,1.28)--(2.305,1.28);
\draw[-{Stealth[length=1.3mm]},orange,line width=.75pt]
 (4.05,5.43)--(4.22,5.43)--(4.22,1.28)--(4.355,1.28);

\node[head,anchor=west] at (.25,3.91) {Training};
\node[small,anchor=east] at (8.15,3.91) {Global feature-row indices};
\foreach \xx/\rk in {1.155/0,3.205/1,5.255/2,7.305/3}{
 \node[head] at (\xx,3.46) {CP \rk};
}

\foreach \j/\lab/\col in {0/-1/gray,1/0/afill,2/1/afill,3/2/afill,
 4/3/afill,5/4/afill,6/5/afill,7/-1/gray,
 8/6/bfill,9/7/bfill,10/8/bfill,11/9/bfill,
 12/-1/gray,13/-1/gray,14/-1/gray,15/-1/gray}{
 \pgfmathtruncatemacro{\grp}{floor(\j/4)}
 \pgfmathtruncatemacro{\pos}{mod(\j,4)}
 \pgfmathsetmacro{\xx}{.465+2.05*\grp+.46*\pos}
 \filldraw[fill=\col,draw=ink!24,line width=.35pt] (\xx-.216,2.76) rectangle (\xx+.216,3.24);
 \node[txt] at (\xx,3.00) {$\lab$};
}

\foreach \xx in {1.155,3.205,5.255}{
 \draw[-{Stealth[length=1.5mm]},draw=ink!75,line width=.8pt]
 (\xx,2.73)--(\xx,2.10) node[midway,right=3pt,small] {fetch};
}

\foreach \xx/\col in {1.155/blue,3.205/blue,5.255/orange,7.305/ink!40}{
 \draw[fill=white,draw=\col,line width=.6pt]
   (\xx-.90,.65)--(\xx+.90,.65)--(\xx+.90,1.86)--(\xx+.69,2.07)--(\xx-.90,2.07)--cycle;
 \fill[gray] (\xx+.69,2.07)--(\xx+.69,1.86)--(\xx+.90,1.86)--cycle;
 \draw[\col,line width=.45pt] (\xx+.69,2.07)--(\xx+.69,1.86)--(\xx+.90,1.86);
 \node[small,font=\sffamily\bfseries\fontsize{6.5}{7.5}\selectfont] at (\xx-.03,1.73) {CPU row cache};
}
\foreach \xx/\lab/\fillcol/\col in {
 .665/A_0/afill/blue,1.155/A_1/afill/blue,1.645/A_2/afill/blue,
 2.715/A_3/afill/blue,3.205/A_4/afill/blue,3.695/A_5/afill/blue,
 4.625/B_0/bfill/orange,5.045/B_1/bfill/orange,5.465/B_2/bfill/orange,5.885/B_3/bfill/orange}{
 \filldraw[fill=\fillcol,draw=\col!65,line width=.4pt] (\xx-.19,1.07) rectangle (\xx+.19,1.49);
 \node[txt] at (\xx,1.28) {$\lab$};
}
\node[small,text=ink!60] at (7.305,1.22) {No feature\\fetch};
\node[small] at (4.18,.28) {$-1$: non-visual (text / padding), kept unchanged};
\end{tikzpicture}
\endgroup
\ \relax
    \caption{ViTreuse exports rollout features to \texttt{/dev/shm} and serves CP-local fetches driven by global feature-row indices.}
    \label{fig:visual-handoff}
\end{figure}
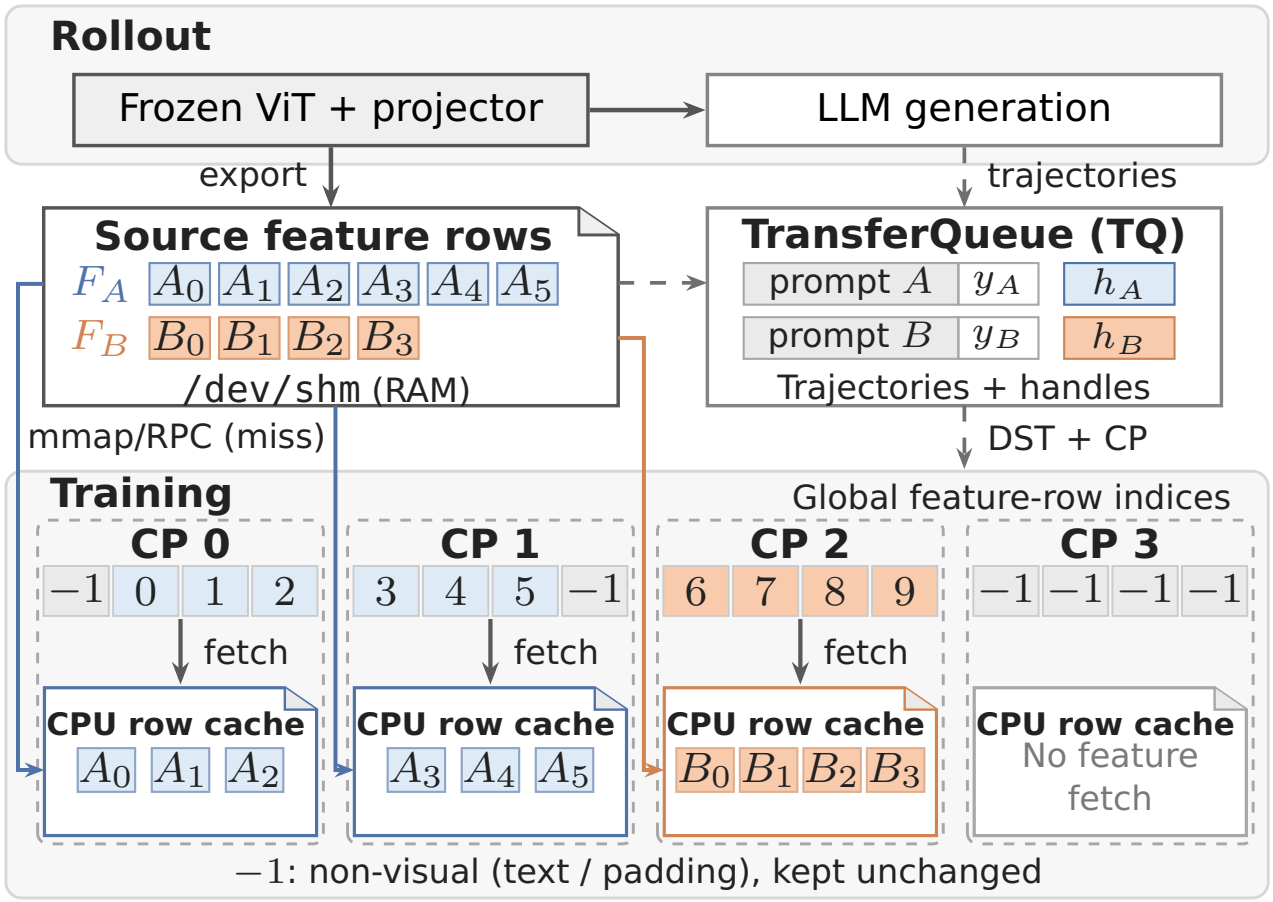

ViTreuse decouples the delivery of frozen visual features from their consumption under heterogeneous execution layouts. Figure~\ref{fig:visual-handoff} illustrates rollout export of media-level feature objects and reconstruction of each training rank's visual inputs after prefix merging and CP partitioning.

\paragraph{Decoupled feature export and delivery.}
During rollout, ViTreuse exports the outputs of the frozen ViT and projector before they enter the language model. For each video $m$, the exported feature matrix $F_m$ has one row per visual token, each matching the language-model embedding dimension. Batched encoder outputs are split into media-level objects by visual-token count, preserving feature-row order.

Each object is stored in rollout-local, RAM-backed shared memory (\texttt{/dev/shm}) and associated with a lightweight handle $h_m$, recording its identity, location, shape, data type, and media-layout metadata. Trajectories sharing a media input can reference the same feature object. ViTreuse propagates handles through TransferQueue (TQ), while feature payloads remain accessible through local memory-mapped reads or direct RPCs to the rollout server. Keeping feature tensors outside TQ avoids duplication across grouped responses and an extra cross-node TQ hop, enabling each CP rank to fetch only the row ranges required by its layout.

\paragraph{Layout-aware feature mapping.}
ViTreuse maintains feature-to-token correspondences through media-to-handle associations and token-to-feature-row indices. When DST selects representative media inputs during prefix merging, their handles are selected in the same order. The selected feature matrices form the microbatch's logically concatenated table; per-media offsets locate individual objects. Each visual token carries a \emph{global feature-row index} into this table; text and padding positions receive $-1$.

These indices undergo the same tree serialization, padding, and CP partitioning operations as their corresponding tokens. Thus, feature handles preserve media identity, while feature indices preserve token-level consumption relationships across execution layout transformations.

\paragraph{Rank-local feature assembly.}
After CP partitioning, each rank deduplicates the global feature-row indices referenced by its local visual tokens and resolves them to source handles and media-local rows. Contiguous rows are coalesced into ranges for efficient retrieval. Retrieved rows form a compact rank-local feature table; remapping converts global to \emph{local feature-row indices}, preserving $-1$.

The assembled features are transferred to the GPU and inserted at the corresponding visual-token positions. Only the input pipeline stage performs feature acquisition and insertion. Both old-log-probability computation and actor update construct mappings for their respective microbatches, while a bounded host cache serves repeated feature requests.

\paragraph{Compatibility and fallback.}
ViTreuse validates feature availability and compatibility before reuse. If compatible features are unavailable, the training engine falls back to the original visual encoding path. The same feature interface supports both shared-prefix and conventional training, allowing ViTreuse to operate independently of DST.

\subsection{Prompt-Affinity Routing}
\label{sec:routing}

Prompt-affinity routing exploits the explicit prompt-sharing relationships of group-based RL to improve replica-local visual feature and prefix KV cache reuse. Unlike cache-state-aware routing~\cite{dynamorouter}, it colocates related requests without explicitly tracking per-replica cache contents.

\paragraph{Prompt-aware replica binding.}
EVidRL hashes complete prompt-token sequences and maintains a bounded LRU mapping from prompt keys to inference replicas. Requests use an existing binding while its replica remains available. Each replica may span multiple tensor-parallel GPUs.

\paragraph{Load-aware request placement.}
For each new or evicted prompt key, EVidRL selects an available replica with the fewest recorded prompt assignments. It breaks ties using the fewest in-flight requests, followed by random selection among any remaining candidates.

EVidRL records the binding and updates the assignment counter. Unavailable replicas are replaced upon subsequent lookup, while clearing the routing map resets both bindings and counters. Requests without prompt IDs or with existing request-level mappings follow the underlying router.

\paragraph{Locality and cross-stage reuse.}
Prompt affinity exposes replica-local reuse opportunities while leaving cache validation and replacement to the inference engine~\cite{sglang}. Beyond rollout efficiency, colocating related requests can improve expert-routing consistency in our MoE routing replay setting, exposing additional computation-sharing opportunities to DST. Prefix KV states remain local to serving; ViTreuse transfers frozen visual features for training reuse.

\section{Implementation}
\label{sec:implementation}

EVidRL extends open-source verl~0.9.1~\cite{hybridflow}, integrating DST and ViTreuse into its Megatron training engine and Prompt Affinity into its SGLang serving engine. Each mechanism can be enabled independently while preserving the RL objective, optimizer, and pipeline scheduler.

\paragraph{Training engine integration.}
DST constructs per-microbatch plans before forward and backward scheduling. A unified forward-step interface supports conventional and shared-prefix execution for old-log-probability computation and actor updates, preserving recorded expert assignments and media associations. \restoredDetail{Old-log-probability computation and actor updates build their plans independently, so a logical trajectory need not occupy the same physical row in both phases.} Logical outputs are restored before loss computation. Participating ranks collectively select the execution path, with conventional fallback respecting the original microbatch token budget.

\paragraph{Cross-engine feature delivery.}
ViTreuse propagates feature handles alongside deferred pixel references through TransferQueue. The input pipeline stage retrieves and remaps features to the training token layout. Step-end garbage collection reclaims exported \texttt{/dev/shm} files. A bounded host-side row cache (8~GiB per GPU by default), keyed by feature identity and row ranges, supports reuse across both training stages within each RL step. Before consumption, ViTreuse checks feature formats, media layouts, selected frozen-weight fingerprints, and input signatures; tensor- and context-parallel ranks collectively choose imported features or visual encoding. Successful reuse bypasses training-side pixel retrieval and encoding for conventional and shared-prefix execution.

\paragraph{Serving engine integration.}
Prompt Affinity extends SGLang's request router with a bounded LRU mapping from prompt keys to inference replicas. Prompt assignments and in-flight request counts guide new bindings, while replica availability and cache resets govern binding invalidation. The mechanism modifies only request placement, leaving cache validation, eviction, and multimodal deduplication to the underlying inference engine.

\section{Evaluation}
\label{sec:eval}

\setcounter{topnumber}{3}
\setcounter{totalnumber}{4}
\renewcommand{\topfraction}{0.85}
\renewcommand{\dbltopfraction}{0.85}
\renewcommand{\textfraction}{0.10}
\renewcommand{\bottomfraction}{0.65}
\clubpenalty=10000
\widowpenalty=10000
\brokenpenalty=100

We first evaluate EVidRL's sustained end-to-end performance and reward progression, followed by cold- and warm-step performance and stage-level costs. We then examine individual reuse mechanisms, workload scalability, microbatch capacity, and numerical consistency.

\subsection{Experimental Setup}
\label{sec:eval-setup}

\paragraph{Model.}
We evaluate EVidRL using DeepSeek-V4-Flash-Vision, a 305B-scale multimodal model. A causal vision encoder and projector convert video inputs into visual embeddings, which the language model combines with textual instructions for autoregressive generation. The language model uses mixture-of-experts routing, compressed sparse attention (CSA), and heavily compressed attention (HCA). During training, the vision encoder, projector, and sparse-attention indexer remain frozen, enabling visual-feature reuse across rollout and training.

\paragraph{Workload and optimization.}
The training dataset consists of video-instruction examples spanning captioning, counting, multiple-choice question answering, grounding, and ordering tasks. Rollout uses a temperature of 1, top-$p$ of 1, top-$k$ of 20, and a maximum response length of 16,384 tokens. GSPO actor updates use group-normalized advantages and task-specific rewards.

\paragraph{System and baselines.}
The timing experiments use Configuration A and Configuration B, which differ in GPU model and GPU count. Training uses BF16 with an MXFP8 recipe.

We compare EVidRL against Baseline, a tuned deployment of the open-source verl~0.9.1 framework~\cite{hybridflow} (Megatron training backend with SGLang rollout replicas), as well as intermediate configurations enabling Prompt Affinity, ViTreuse, or DST with Prompt Affinity (denoted as Prefix). Baseline retains verl~0.9.1's standard production optimizations---including tuned distributed training, dynamic microbatch token budgeting with padding removal, SGLang's native prefix KV caching and multimodal visual deduplication, least-in-flight replica routing, TransferQueue-based data transfer, and MoE routing replay---while disabling only EVidRL's three reuse mechanisms. The five-step configurations share the same verl~0.9.1 software stack and training settings, but independently sample their responses during online execution.

Prior shared-prefix training systems~\cite{treetraining,arealdta,dualkv,prefixflow,augtree} target dense token-level attention and cannot be directly evaluated on our 305B compressed-attention long-video workload: they lack operators for branch-dependent CSA/HCA overlapping compression and path-restricted sparse indexing, do not support cross-rank compressed-entry exchange across nonadjacent context-parallel ranks required to avoid OOM at 305B scale, and omit cross-engine visual reuse and MoE routing-replay coordination. Instead, our intermediate configurations (\texttt{Prefix} and \texttt{ViTreuse}) and targeted analyses (Figure~\ref{fig:eval-routing-prefix}) isolate the contribution of each mechanism.

\begin{figure*}[t]
    \centering
    \includegraphics[width=\textwidth,trim={0bp 4.95bp 0bp 0.00bp},clip]{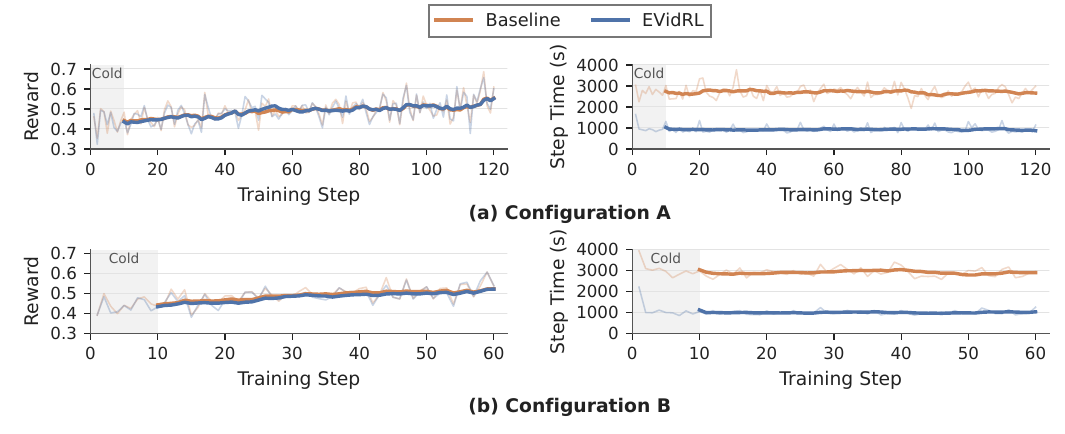}
    \caption{\timingUpdate{Training reward (left) and step time (right) in (a) Configuration A and (b) Configuration B. EVidRL sustains end-to-end speedups over extended training with reward progression similar to Baseline. Thin curves show per-step values; solid bold curves show 10-step trailing averages. Gray shading marks the first 10 warm-up steps (Cold).}}
    \label{fig:eval-long-horizon}
\end{figure*}

\paragraph{Evaluation methodology.}
For each five-step configuration, we conduct one online run and average Steps~2--5, excluding the cold-start step. Recorded step and generation latencies include external scoring waits. Reported system-step and rollout latencies subtract only the exposed Judge tail: the nonnegative interval between the latest response completion and the final scoring event. We apply this adjustment per step before averaging, retaining all other rollout overheads. Training latency includes old-log-probability computation and actor updates. Controlled replays and request-trace analyses further characterize individual mechanisms.

\paragraph{Long-horizon configurations.}
To evaluate sustained end-to-end efficiency and reward progression, we additionally compare EVidRL and Baseline over extended training in both configurations. Table~\ref{tab:long-horizon} summarizes the settings and warm-step efficiency for the 120-step and 60-step timing comparisons in Configurations A and B, respectively (Figure~\ref{fig:eval-long-horizon}). Unless otherwise noted, online experiments use the global batch size of Configuration A. Both timing configurations use eight responses per prompt, a PPO mini-batch of 64 prompts, and full activation recomputation with one language-model layer per checkpoint.

\begin{table}[!htb]
    \centering
    \footnotesize
    \setlength{\tabcolsep}{1.3pt}
    \renewcommand{\arraystretch}{1.05}
    {\color{black}\begin{tabular}{@{}lcccc@{}}
    \toprule
    & \multicolumn{2}{c}{Configuration A} & \multicolumn{2}{c}{Configuration B} \\
    \cmidrule(lr){2-3}\cmidrule(l){4-5}
    & Baseline & EVidRL & Baseline & EVidRL \\
    \midrule
    \multicolumn{5}{@{}l}{\textbf{Settings}} \\
    Global batch (prompts) & 64 & 64 & 128 & 128 \\
    Training steps & 120 & 120 & 60 & 60 \\
    Checkpoint interval & 10 & 10 & 4 & 4 \\
    \midrule
    \textbf{Results} & \multicolumn{2}{c}{Steps 11--120} & \multicolumn{2}{c}{Steps 11--60} \\
    \cmidrule(lr){2-3}\cmidrule(l){4-5}
    Step total (h) & 82.69 & 28.15 & \timingUpdate{40.37} & 13.92 \\
    Mean step (s) & 2,706.2 & 921.2\,\textcolor{red}{($2.94\times$)} & \timingUpdate{2,906.7} & 1,002.1\,\textcolor{red}{($2.90\times$)} \\
    \bottomrule
\end{tabular}
}
    \caption{Long-horizon RL settings and end-to-end performance in Configurations A and B, with speedups of $2.94\times$ and $2.90\times$, respectively. All timings exclude the first 10 warm-up RL steps.}
    \label{tab:long-horizon}
\end{table}

\subsection{End-to-End and Long-Horizon Results}
\label{sec:eval-online}
\label{sec:eval-longrun}

To evaluate sustained end-to-end efficiency and reward progression, we compare EVidRL against the tuned verl~0.9.1 Baseline in both configurations. Within each configuration, we use identical hyperparameters and track both reward progression and step latency (Figure~\ref{fig:eval-long-horizon}). To characterize sustained system performance beyond cold-start overheads, Table~\ref{tab:long-horizon} summarizes cumulative and mean step times over Steps~11--120 and Steps~11--60, respectively, excluding the first ten warm-up steps.

\paragraph{Sustained end-to-end efficiency.}
The right-hand plots of Figure~\ref{fig:eval-long-horizon}(a--b) and Table~\ref{tab:long-horizon} compare the step times of Baseline and EVidRL. Across warm Steps~11--120 in Configuration A, mean step time falls from 2,706.2 to 921.2~s, sustaining a $2.94\times$ speedup and reducing logged step time from 82.69 to 28.15~hours. For Steps~11--60 in Configuration B, Table~\ref{tab:long-horizon} reports mean step times of \timingUpdate{2,906.7}~s for Baseline and 1,002.1~s for EVidRL, corresponding to a \timingUpdate{$2.90\times$} speedup and \timingUpdate{40.37} versus 13.92~hours of step time. EVidRL records zero ViTreuse fallbacks across all 120 steps. Totals exclude rolled-back work and downtime outside step timers.

\paragraph{Reward progression over extended training.}
The left-hand plot of Figure~\ref{fig:eval-long-horizon}(a) shows that EVidRL closely tracks Baseline's reward trajectory. Across warm Steps~11--120 in Configuration A, mean rewards are 0.4938 for EVidRL and 0.4934 for Baseline; in Configuration B, over Steps~11--60 the means are 0.4921 and 0.5003. Over the final ten steps, mean rewards remain close: 0.5517 versus 0.5537 in Configuration A, and 0.5219 versus 0.5233 in Configuration B (Figure~\ref{fig:eval-long-horizon}(b), left). These trajectories show similar reward progression.

\begin{table}[!htb]
    \centering
    \small
    \setlength{\tabcolsep}{3.5pt}
    \renewcommand{\arraystretch}{1.05}
    \begin{tabular}{@{}lccccc@{}}
        \toprule
        \multirow{2}{*}{Phase} & Vol./DP & \multicolumn{3}{c}{Source Mix (\%)} & Time \\
        \cmidrule(lr){3-5}
         & (GiB) & RPC & Local shm & Cache & (s) \\
        \midrule
        Rollout export & 2.34$^\dagger$ & -- & 100.0 & -- & 2.15 \\
        Old-log-prob & 10.24 & 73.7 & 24.8 & 1.5 & 4.23 \\
        Actor update & 10.06 & 33.2 & 11.4 & 55.4 & 1.97 \\
        \midrule
        Training read sum & 20.30 & 53.6 & 18.2 & 28.2 & 6.20$^\ddagger$ \\
        \bottomrule
    \end{tabular}
    \caption{Measured per-step ViTreuse I/O volume, data-source mix, and critical-path latency over a 120-step EVidRL run (100\% hit rate, 0 fallbacks).
    $^\dagger$Per SGLang replica.
    $^\ddagger$Sum of stage-level rank-max means (validate + fetch + H2D); the measured per-step read mean for one data-parallel group is 6.36~s (P90 7.43~s, max 9.13~s).}
    \label{tab:vitreuse-overhead}
\end{table}

\paragraph{Feature-reuse overhead.}
Table~\ref{tab:vitreuse-overhead} quantifies feature-export and training-read overheads over the 120-step EVidRL run, where ViTreuse sustains a 100\% hit rate with zero fallbacks. Full-budget 65,472-token BF16 videos occupy 511.5~MiB (299~MiB/prompt mean), and across 2,205 logged exports (895.3~GiB), \texttt{/dev/shm} writes sustain 1.09~GiB/s (451~ms for full-budget videos; $<0.9\%$ of rollout). During training, the per-GPU host row cache peaks at 2.38~GiB mean (3.02~GiB max, within its 8~GiB cap), serving 55.4\% of actor-update reads from CPU memory, while deferred pixel loading avoids 11.5--11.7~GiB/step of TransferQueue pixel fetches. Combined export and read overheads remain under 9~s/step ($<1\%$ of step time and 2.3\% of training).

We next use the five-step multi-configuration runs to distinguish cold-start behavior, warm-step system performance, and the contribution of each execution stage.

\begin{figure}[!htb]
    \centering
    \includegraphics[width=\columnwidth,trim={0bp 17.97bp 0bp 0.00bp},clip]{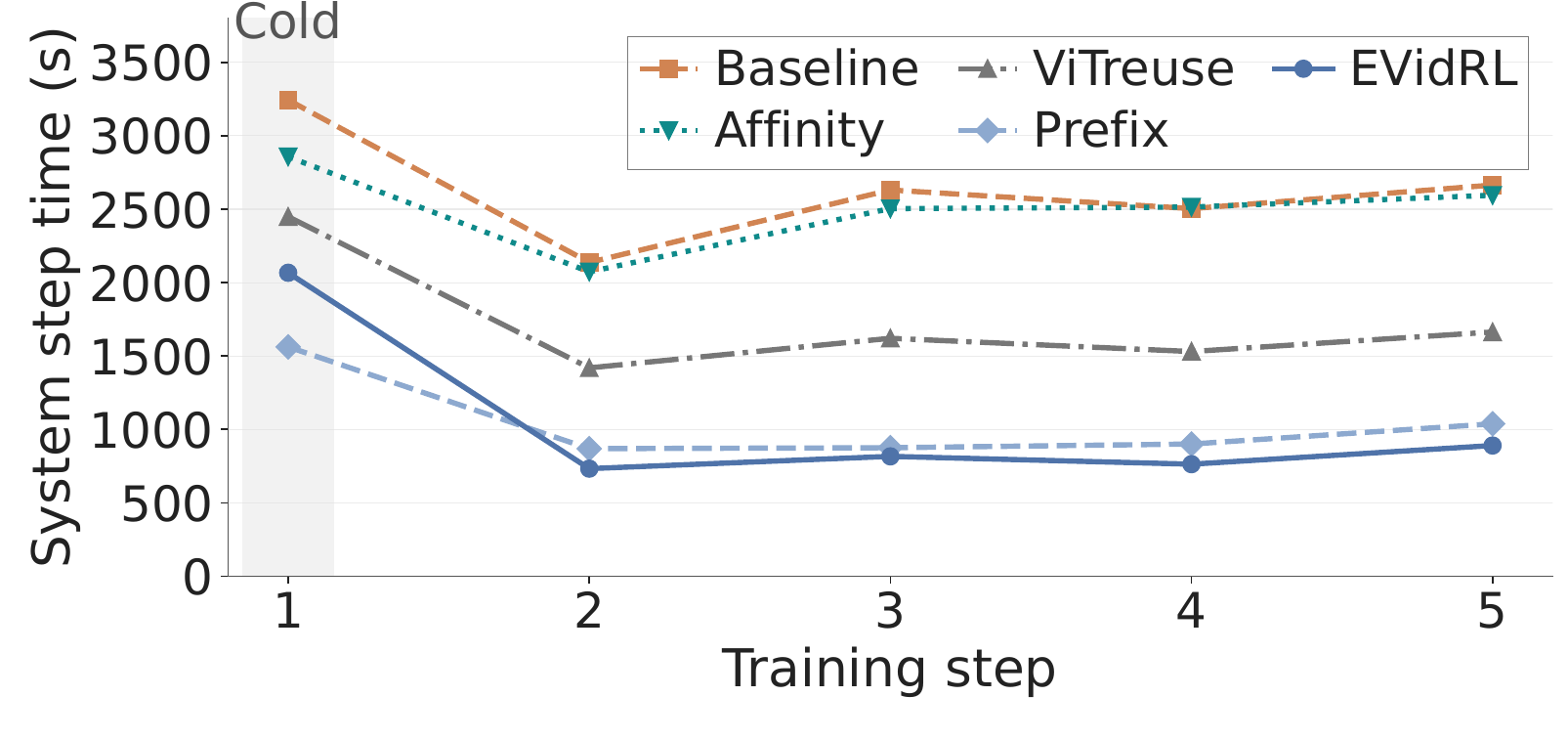}
    \caption{Online RL step latency across configurations.}
    \label{fig:eval-system-steps}
\end{figure}

\paragraph{Cold and warm performance.}
After excluding the exposed Judge tail, EVidRL achieves a $3.1\times$ system speedup over Baseline across the measured warm RL steps and delivers the lowest adjusted latency in every warm step (Figure~\ref{fig:eval-system-steps}). Cold-step rankings vary across configurations.

\begin{figure}[!htb]
    \centering
    \includegraphics[width=\columnwidth,trim={0bp 8.55bp 0bp 3bp},clip]{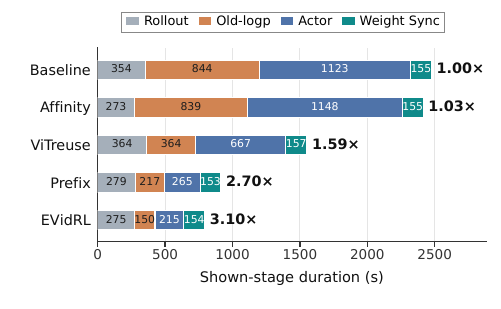}
    \caption{Warm-step latency by stage, showing lower old-log-probability and actor-update costs with EVidRL.}
    \label{fig:eval-stage-breakdown}
\end{figure}

\paragraph{Stage-wise breakdown.}
Figure~\ref{fig:eval-stage-breakdown} shows that the largest gains come from training, where old-log-probability computation and actor updates drop from 1,967~s under Baseline to 365~s under EVidRL ($5.39\times$). The intermediate configurations confirm that all three mechanisms contribute additively: ViTreuse alone cuts training time to 1,031~s ($1.91\times$ training, $1.59\times$ system), Prefix (DST with Prompt Affinity) cuts it to 482~s ($4.08\times$ training, $2.70\times$ system), and adding ViTreuse on top of Prefix eliminates a further 24.3\% of the remaining training time ($1.32\times$). Judge-adjusted rollout latency improves by $1.29\times$, while weight synchronization remains at 153--157~s.

The larger training speedup highlights the value of reuse across the RL pipeline.

\subsection{Effectiveness of Individual Mechanisms}
\label{sec:eval-mechanisms}

\paragraph{DST: effectiveness of prefix sharing.}
\label{sec:eval-prefix}

\begin{figure}[!htb]
    \centering
    \includegraphics[width=\columnwidth,trim={0bp 4.35bp 0bp 23.06bp},clip]{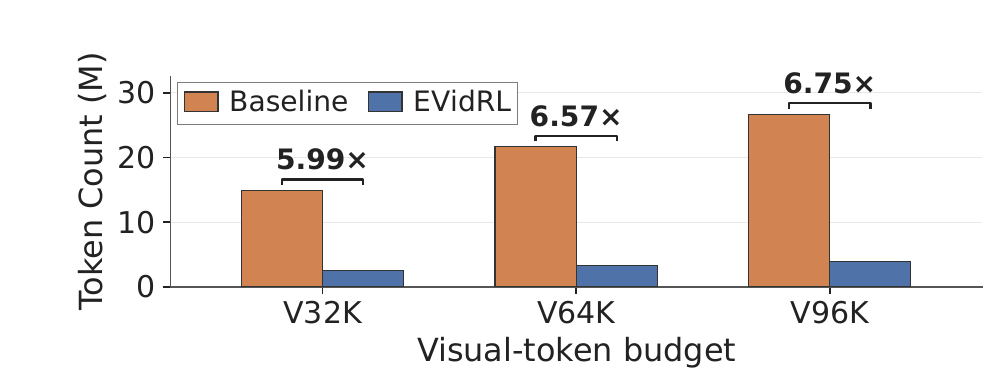}
    \caption{Physical token rows before and after DST, illustrating the removal of repeated prefixes across visual workloads.}
    \label{fig:eval-row-compression}
\end{figure}

DST achieves token-row compression ratios of $5.99$--$6.75\times$ across the evaluated visual workloads (Figure~\ref{fig:eval-row-compression}).

\begin{figure}[!htb]
    \centering
    \includegraphics[width=\columnwidth,trim={0bp 0.00bp 0bp 1.84bp},clip]{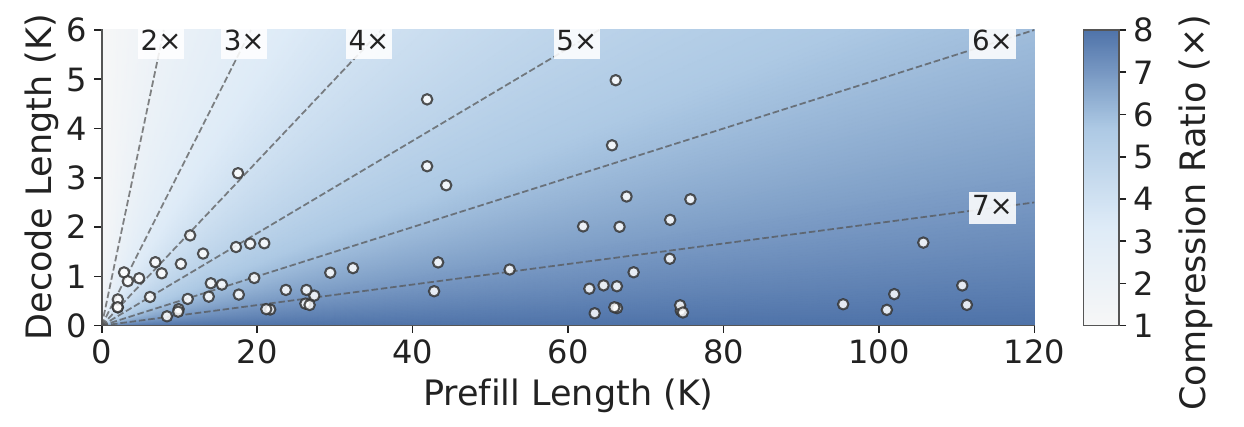}
    \caption{Theoretical token-row compression across prefill and decode lengths under complete prefix sharing.}
    \label{fig:eval-prefix-lengths}
\end{figure}

Figure~\ref{fig:eval-prefix-lengths} combines an analytical model of complete prefix sharing with 64 observed prompts, using the mean response length of each eight-response group. Long prompts with short responses approach the theoretical compression limit of $8\times$, whereas longer responses increase the fraction of branch-specific computation. Actual compression depends on computational compatibility and execution layout.

These results confirm that the pronounced asymmetry between prompt and response lengths in long-video RL provides substantial opportunities for shared-prefix training. Realized latency benefits additionally depend on operator efficiency and distributed communication overhead.

\paragraph{ViTreuse: benefits and overheads.}
\label{sec:eval-vitreuse}

\begin{figure}[!htb]
    \centering
    \includegraphics[width=\columnwidth,trim={0bp 12.95bp 0bp 7.66bp},clip]{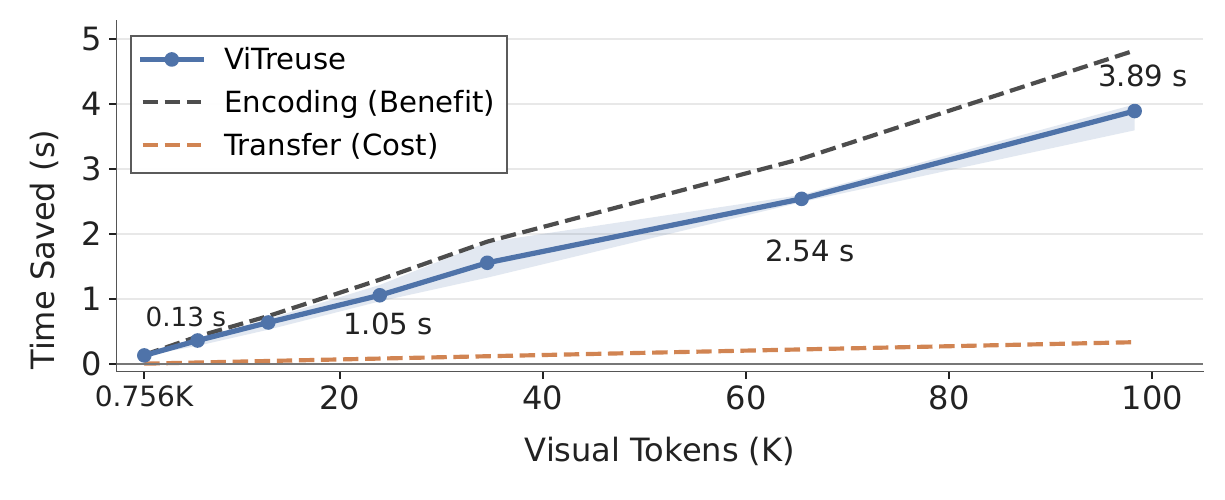}
    \caption{Estimated encoding savings and feature delivery costs across visual sequence lengths. Shading indicates the interquartile range of net savings within each length bin.}
    \label{fig:eval-vitreuse-estimated}
\end{figure}

Figure~\ref{fig:eval-vitreuse-estimated} quantifies the trade-off between avoiding repeated visual encoding and transferring reusable features. Using serving-side encoding latency as a proxy for training-side recomputation, we estimate net savings after accounting for feature export and consumption costs. Median estimated savings increase from 0.13 to 3.89 seconds per video with visual length. Avoided encoding cost grows faster than feature delivery cost for longer videos, increasing absolute savings.

\begin{figure}[!htb]
    \centering
    \includegraphics[width=\columnwidth,trim={0bp 5.93bp 0bp 7.66bp},clip]{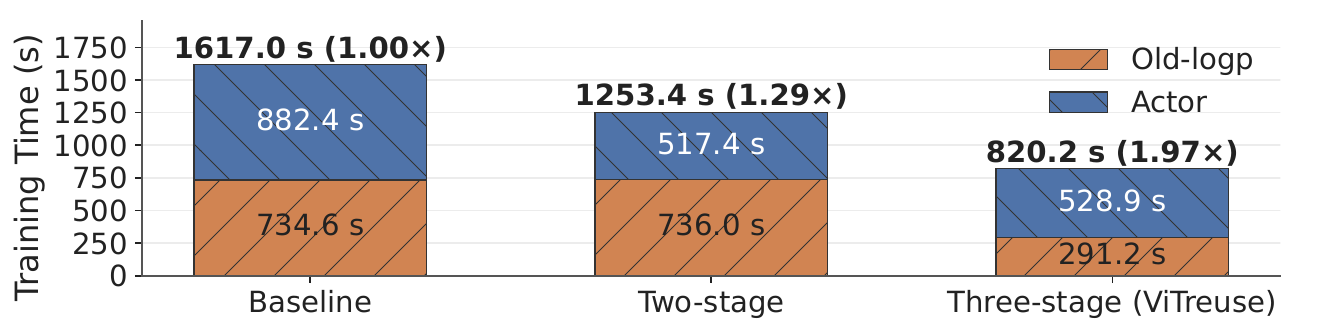}
    \caption{Cross-stage visual feature reuse reduces training latency beyond the savings from actor-only reuse.}
    \label{fig:eval-vitreuse-scope}
\end{figure}

Controlled training replays evaluate cross-stage visual reuse (Figure~\ref{fig:eval-vitreuse-scope}). Reusing rollout features only during actor updates achieves a $1.29\times$ training speedup, whereas extending reuse to old-log-probability computation increases the speedup to $1.97\times$. This demonstrates the importance of retaining reusable visual features across both training consumers rather than optimizing either stage in isolation.

The measured feature-delivery overheads of the long-horizon run are summarized in Table~\ref{tab:vitreuse-overhead}.

\paragraph{Prompt Affinity: request locality and computation reuse.}
\label{sec:eval-routing}

\begin{figure}[!htb]
    \centering
    \vspace{-7pt}
    \setlength{\abovecaptionskip}{4pt}
    \includegraphics[width=\columnwidth]{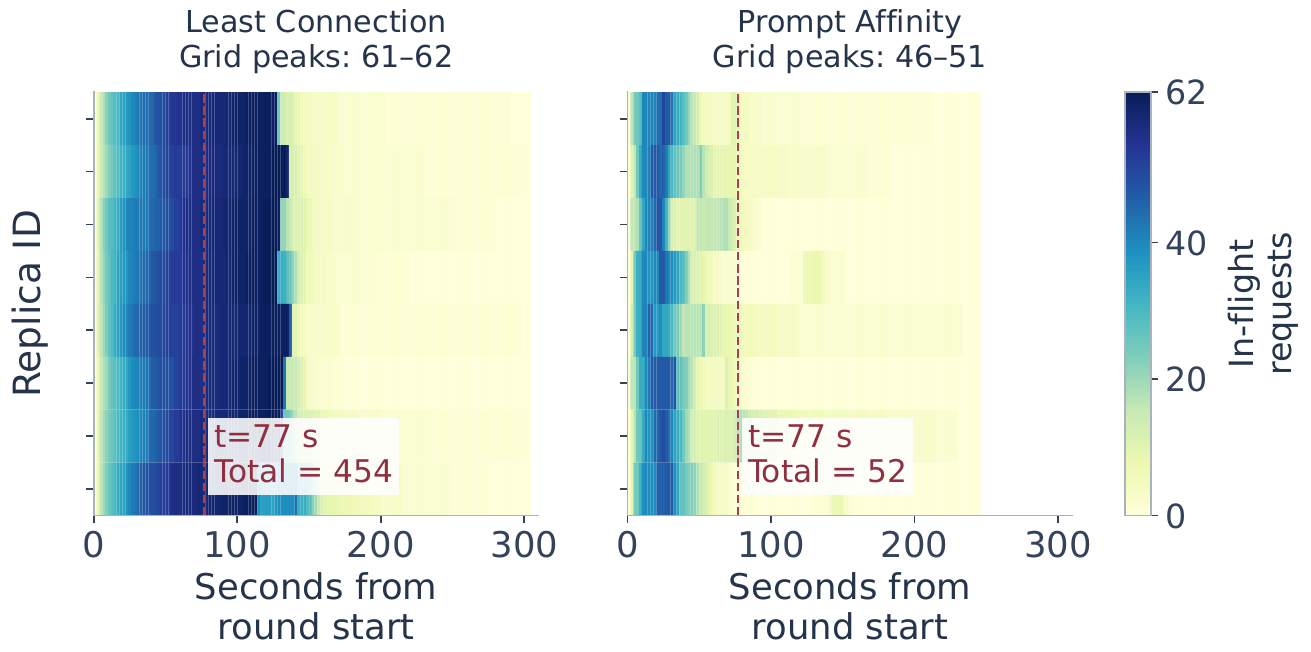}
    \caption{Replica-level in-flight requests show how Prompt Affinity changes congestion relative to Least Connection.}
    \label{fig:eval-routing-inflight}
    \vspace{-7pt}
\end{figure}

\begin{figure}[!htb]
    \centering
    \includegraphics[width=\columnwidth,trim={0bp 24.65bp 0bp 44.00bp},clip]{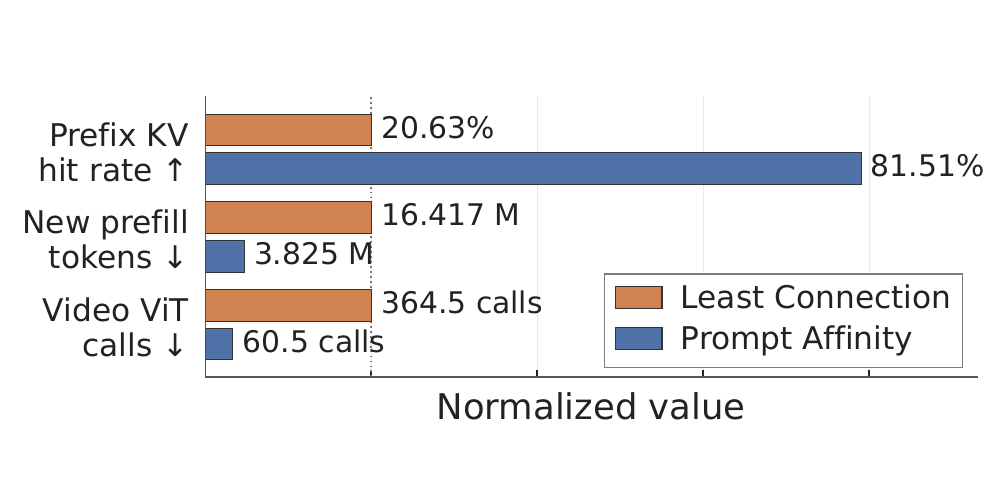}
    \caption{Prefix-KV cache reuse, new prefill computation, and visual encoding under different routing policies.}
    \label{fig:eval-routing-reuse}
\end{figure}

Compared with Least Connection, Prompt Affinity reduces rollout batch completion time from 304.5 to 246.4 seconds, with the in-flight request population draining earlier (Figure~\ref{fig:eval-routing-inflight}). The improvement is accompanied by increased computation reuse: the prefix-KV cache hit rate rises from 20.6\% to 81.5\%, new prefill computation decreases, and video-encoder invocations are reduced by 83.4\% (Figure~\ref{fig:eval-routing-reuse}).

\begin{figure}[!htb]
    \centering
    \includegraphics[width=\columnwidth,trim={0bp 3.36bp 0bp 1.63bp},clip]{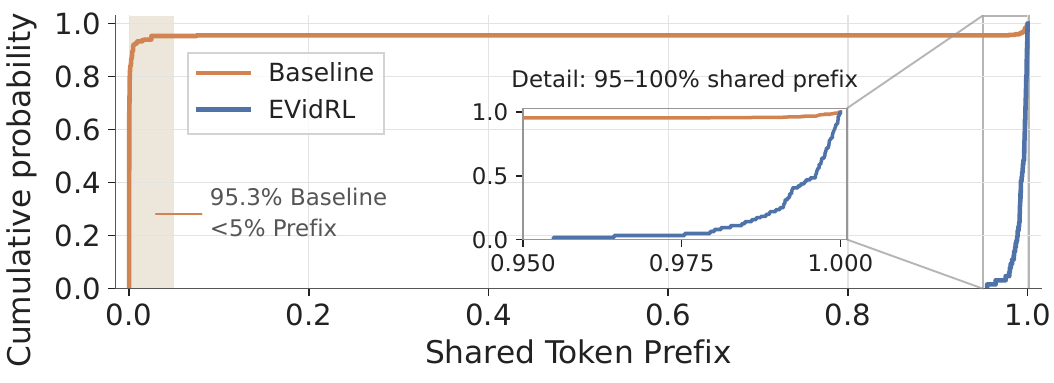}
    \caption{Route-compatible prefix sharing under Baseline and EVidRL highlights the need for consistent routing.}
    \label{fig:eval-routing-prefix}
\end{figure}

Beyond rollout efficiency, request locality is also relevant to shared-prefix training under MoE routing replay. Figure~\ref{fig:eval-routing-prefix} shows that route-compatible prefixes cover an average of 99.27\% of the prompt under the combined EVidRL configuration, whereas 95.3\% of Baseline trajectory-pair comparisons retain less than 5\% of their common prompt.

Prefix sharing requires not only identical token sequences but also consistent expert assignments. Independent prefills across replicas can introduce numerical variations that lead to divergent expert assignments, truncating otherwise shareable prefixes. Prompt Affinity promotes routing consistency by facilitating the reuse of cached prefixes and their associated expert assignments. EVidRL therefore combines DST with Prompt Affinity to enable more effective prefix reuse.

\subsection{Scalability, Capacity, and Correctness}
\label{sec:eval-consistency}
\label{sec:eval-length}

\begin{figure}[!htb]
    \centering
    \includegraphics[width=\columnwidth]{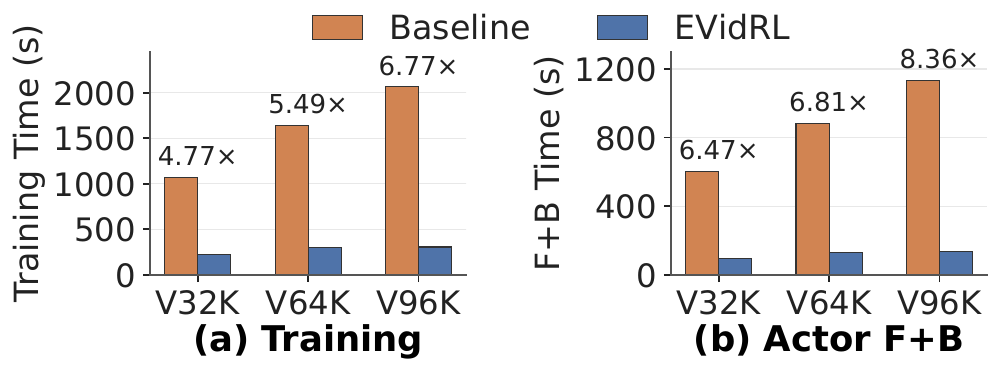}
    \caption{Training and actor forward--backward latency across visual workloads, showing that EVidRL maintains its advantage as visual input grows.}
    \label{fig:eval-length}
\end{figure}

\paragraph{Performance across visual workloads.}

EVidRL achieves substantial training speedups across V32K, V64K, and V96K workloads (Figure~\ref{fig:eval-length}). Overall training speedups range from $4.77\times$ to $6.77\times$, while actor forward--backward computation improves by $6.47$--$8.36\times$. The larger improvements in longer-video settings are consistent with their greater opportunities for computation reuse. These measurements cover three workload configurations with different visual lengths, batch compositions, and token budgets.

\paragraph{Microbatch capacity and memory efficiency.}
\label{sec:eval-capacity}

\begin{figure}[!htb]
    \centering
    \setlength{\abovecaptionskip}{4pt}
    \includegraphics[width=\columnwidth,trim={0bp 13.079bp 0bp 9.327bp},clip]{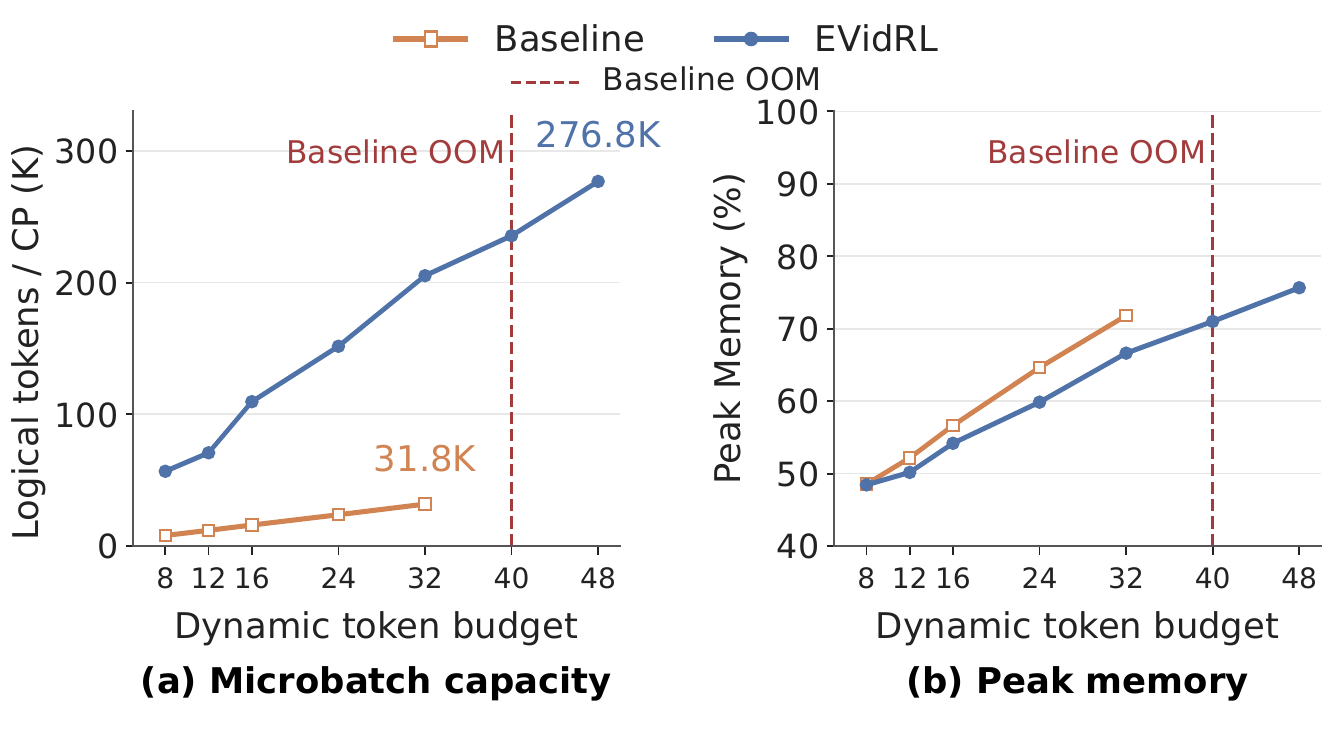}
    \caption{Logical microbatch capacity normalized by context-parallel degree (a) and peak memory fraction (b).}
    \label{fig:eval-capacity}
\end{figure}

Shared-prefix execution also improves memory efficiency by reducing the physical rows required to represent logical trajectories. At the same 32K token budget, EVidRL accommodates 205.2K CPU-planned logical tokens normalized by CP size, compared with 31.8K for Baseline, while maintaining a lower peak allocated-memory fraction (Figure~\ref{fig:eval-capacity}).

EVidRL successfully executes at a token budget of 48K, whereas Baseline's highest successful tested budget is 32K and encounters an out-of-memory error at 40K. Across their respective highest successful configurations, EVidRL accommodates $8.70\times$ more planned logical tokens. Computation sharing thus improves both execution efficiency and the logical workload capacity of training microbatches by avoiding repeated storage of shared-prefix states.

\begin{figure}[!htb]
    \centering
    \setlength{\abovecaptionskip}{4pt}
    \includegraphics[width=\columnwidth,trim={0bp 21.309bp 0bp 0bp},clip]{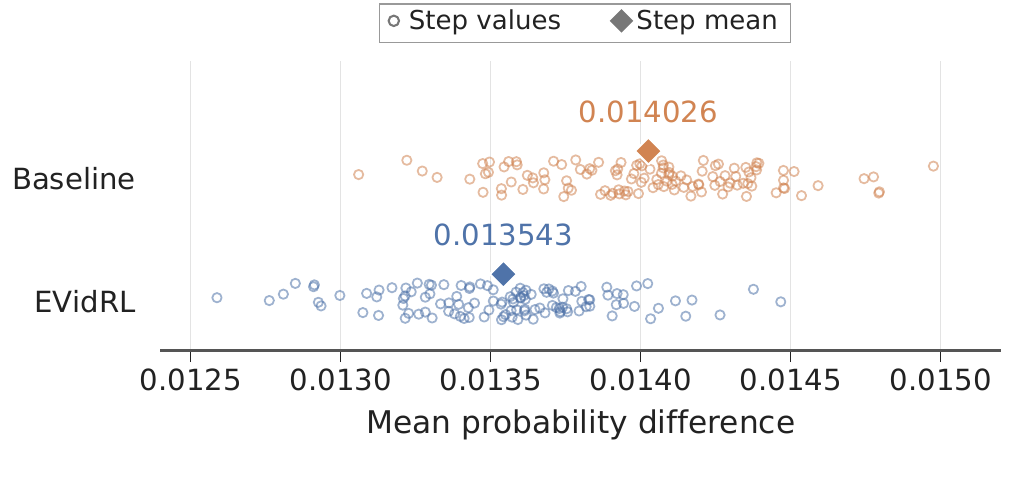}
    \caption{Training--rollout probability differences over 120 RL steps. Circles show per-step mean absolute differences; diamonds mark means across steps.}
    \label{fig:eval-probability}
    \vspace{-6pt}
\end{figure}

\paragraph{Numerical consistency.}
Figure~\ref{fig:eval-probability} shows comparable training--rollout probability agreement in Configuration A. The mean absolute difference between rollout and recomputed old probabilities is 0.01354 for EVidRL versus 0.01403 for Baseline, indicating that computation reuse does not amplify training--rollout numerical discrepancies. Figure~\ref{fig:eval-long-horizon} also shows similar reward trends and levels in both configurations, suggesting that EVidRL preserves learning progress during extended training. Together, these results provide complementary empirical evidence for EVidRL's numerical consistency from both numerical and learning perspectives.

\section{Related Work}
\label{sec:related}

\paragraph{Shared-prefix training.}
Prior work exploits shared prefixes to reduce redundant computation in preference optimization and group-based RL~\cite{dpoprefix,prefixgrouper}. Tree-based training shares common token histories while preserving gradient propagation~\cite{treetraining,arealdta}, while specialized kernels and scheduling techniques extend reuse within and across microbatches~\cite{dualkv,prefixflow}. Recent systems further explore prefix sharing under linear attention architectures~\cite{harts}, distributed workload balancing~\cite{psrl}, and context-parallel execution~\cite{augtree}. Unlike prior shared-prefix training approaches, EVidRL jointly addresses branch-dependent compression, path-restricted sparse attention, and cross-rank dependencies to support compressed attention under context parallelism in long-video RL.

\paragraph{Visual feature reuse and RL orchestration.}
Multimodal systems exploit the separation between visual encoding and language-model execution to improve efficiency. LongVILA adopts distinct parallelization strategies for visual encoding and language-model training~\cite{longvila}, while EPDServe disaggregates encoding, prefill, and decoding~\cite{epdserve}. VLCache exploits visual embedding caching and selective recomputation for visual KV reuse~\cite{vlcache}. Meanwhile, HybridFlow and RollArt coordinate heterogeneous execution stages in RL training~\cite{hybridflow,rollart}, and Rollplex overlaps response-independent prefix computation with rollout decoding~\cite{rollplex}. EVidRL complements these approaches by reusing frozen visual features across inference and training while preserving feature-to-token mappings through shared-prefix merging and context parallelism.

\paragraph{Inference caching and request scheduling.}
Existing inference systems reduce redundant computation through paged KV storage~\cite{vllm}, radix-tree-based prefix caching~\cite{sglang}, reusable prompt modules~\cite{promptcache}, and shared-prefix attention~\cite{hydragen}. Cache-aware scheduling further exploits request locality while accounting for replica load~\cite{sglang,preble}. Rather than explicitly tracking replica-local cache states, EVidRL leverages the inherent prompt-sharing structure of group-based RL to establish lightweight prompt-to-replica bindings. Beyond improving inference cache locality, request placement in EVidRL also facilitates shared computation during subsequent training under MoE routing replay.

\section{Conclusion}
\label{sec:conclusion}

In this paper, we present EVidRL, a redundancy-aware execution framework that exploits the inherent prompt-sharing structure of long-video RL to coordinate computation reuse throughout the RL pipeline. Specifically, EVidRL introduces three complementary techniques: distributed shared-prefix training (DST) for compressed attention under context parallelism, cross-engine visual feature reuse (ViTreuse), and prompt-affinity routing to improve cache locality during rollout. Long-horizon evaluations on a 305B-scale multimodal model yield end-to-end speedups of $2.94\times$ and $2.90\times$ over the baseline across two distinct experimental configurations, respectively, after a 10-step warm-up. Additionally, EVidRL also maintains comparable reward progression and training–rollout numerical consistency over 120 RL steps. Further evaluations characterize each mechanism's benefits, overheads, and scalability, highlighting the effectiveness of coordinated computation reuse across execution boundaries in large-scale long-video RL.

\clearpage
\bibliographystyle{plain}
\bibliography{references}

\begin{thebibliography}{10}

\bibitem{augtree}
Yubing Bao, Zhihui Lu, Qiang Duan, Yuedong Xu, Sen Liu, and Pan Zhou.
\newblock Splitting prompt prefill from response replay for context-parallel long-context {LLM} post-training.
\newblock {\em arXiv preprint arXiv:2609.33133}, 2026.

\bibitem{longrl}
Yukang Chen, Wei Huang, Baifeng Shi, Qinghao Hu, Hanrong Ye, Ligeng Zhu, Zhijian Liu, Pavlo Molchanov, Jan Kautz, Xiaojuan Qi, Sifei Liu, Hongxu Yin, Yao Lu, and Song Han.
\newblock Scaling {RL} to long videos.
\newblock In {\em Advances in Neural Information Processing Systems}, volume~38, pages 172842--172870. Curran Associates, Inc., 2025.

\bibitem{longvila}
Yukang Chen, Fuzhao Xue, Dacheng Li, Qinghao Hu, Ligeng Zhu, Xiuyu Li, Yunhao Fang, Haotian Tang, Shang Yang, Zhijian Liu, Ethan He, Hongxu Yin, Pavlo Molchanov, Jan Kautz, Jim Fan, Yuke Zhu, Yao Lu, and Song Han.
\newblock {LongVILA}: Scaling long-context visual language models for long videos.
\newblock In {\em International Conference on Learning Representations}, volume 2025, pages 18227--18246, 2025.

\bibitem{videor1}
Kaituo Feng, Kaixiong Gong, Bohao Li, Zonghao Guo, Yibing Wang, Tianshuo Peng, Junfei Wu, Xiaoying Zhang, Benyou Wang, and Xiangyu Yue.
\newblock {Video-R1}: Reinforcing video reasoning in {MLLMs}.
\newblock In {\em Advances in Neural Information Processing Systems}, volume~38, pages 99114--99137. Curran Associates, Inc., 2025.

\bibitem{dualkv}
Jiading Gai, Shuai Zhang, Xiang Song, Yuyang~(Bernie) Wang, and George Karypis.
\newblock {DualKV}: Shared-prompt flash attention for efficient {RL} training with large rollouts and long contexts.
\newblock In {\em Advances in Neural Information Processing Systems (NeurIPS)}, 2026.
\newblock Accepted paper; to appear.

\bibitem{rollart}
Wei Gao, Yuheng Zhao, Tianyuan Wu, Shaopan Xiong, Weixun Wang, Dakai An, Lunxi Cao, Dilxat Muhtar, Zichen Liu, Haizhou Zhao, Ju~Huang, Siran Yang, Yongbin Li, Wenbo Su, Jiamang Wang, Lin Qu, Bo~Zheng, and Wei Wang.
\newblock {RollArt}: Disaggregated multi-task agentic {RL} training at scale.
\newblock In {\em 20th USENIX Symposium on Operating Systems Design and Implementation (OSDI 26)}, pages 863--881. USENIX Association, 2026.

\bibitem{promptcache}
In~Gim, Guojun Chen, Seung seob Lee, Nikhil Sarda, Anurag Khandelwal, and Lin Zhong.
\newblock {Prompt Cache}: Modular attention reuse for low-latency inference.
\newblock In {\em Proceedings of Machine Learning and Systems}, volume~6, pages 325--338, 2024.

\bibitem{hydragen}
Jordan Juravsky, Bradley Brown, Ryan Ehrlich, Daniel~Y. Fu, Christopher R{\'e}, and Azalia Mirhoseini.
\newblock {Hydragen}: High-throughput {LLM} inference with shared prefixes.
\newblock {\em arXiv preprint arXiv:2402.05099}, 2024.

\bibitem{vllm}
Woosuk Kwon, Zhuohan Li, Siyuan Zhuang, Ying Sheng, Lianmin Zheng, Cody~Hao Yu, Joseph~E. Gonzalez, Hao Zhang, and Ion Stoica.
\newblock Efficient memory management for large language model serving with {PagedAttention}.
\newblock In {\em Proceedings of the 29th Symposium on Operating Systems Principles}, pages 611--626. ACM, 2023.

\bibitem{prefixflow}
Pengbo Li, Feiyuan Zhang, Guangming Sheng, Guangxin He, Di~Chai, Ziniu Li, Taiqiang Wu, Han Tian, Wenyu Mao, Binhang Yuan, and Kai Chen.
\newblock {PrefixFlow}: Training-time {KV} caching for schedule-level prefix reuse in {LLM RL} training.
\newblock In {\em 2026 ACM SIGOPS Annual Technical Conference (ATC)}, 2026.
\newblock Accepted paper.

\bibitem{prefixgrouper}
Zikang Liu, Tongtian Yue, Yepeng Tang, Longteng Guo, Junxian Cai, Qingbin Liu, Xi~Chen, and Jing Liu.
\newblock {Prefix Grouper}: Efficient {GRPO} training through shared-prefix forward.
\newblock {\em arXiv preprint arXiv:2506.05433}, 2025.

\bibitem{rollplex}
Hanfeng Lu, Tianyu Feng, Suyi Li, Yuheng Zhao, Wei Gao, Shaopan Xiong, Ju~Huang, Siran Yang, Jiamang Wang, Lin Qu, and Wei Wang.
\newblock {Rollplex}: Cross-phase {GPU} spatial sharing for vision language model post-training.
\newblock {\em arXiv preprint arXiv:2608.14498}, 2026.

\bibitem{harts}
Boyuan Meng, Peihua Bao, Hong Liu, Xiaowei Zhu, Chao Wang, Gen Li, and Zhenxuan Pan.
\newblock {HARTS}: A prefix-sharing training system for agentic {RL} with hybrid-attention models.
\newblock {\em arXiv preprint arXiv:2608.28158}, 2026.

\bibitem{dynamorouter}
{NVIDIA}.
\newblock {NVIDIA Dynamo}: {KV}-aware routing.
\newblock Documentation. \url{https://docs.nvidia.com/dynamo/latest/knowledge-base/concepts/system-architecture/kv-aware-routing}.
\newblock Accessed November 15, 2026.

\bibitem{vlcache}
Shengling Qin, Hao Yu, Chenxin Wu, Zheng Li, Yizhong Cao, Zhengyang Zhuge, Yuxin Zhou, Wentao Yao, Yi~Zhang, Zhengheng Wang, Shuai Bai, Jianwei Zhang, and Junyang Lin.
\newblock {VLCache}: Computing 2\% vision tokens and reusing 98\% for vision-language inference.
\newblock {\em arXiv preprint arXiv:2512.12977}, 2025.

\bibitem{deepseekmath}
Zhihong Shao, Peiyi Wang, Qihao Zhu, Runxin Xu, Junxiao Song, Xiao Bi, Haowei Zhang, Mingchuan Zhang, Y.~K. Li, Y.~Wu, and Daya Guo.
\newblock {DeepSeekMath}: Pushing the limits of mathematical reasoning in open language models.
\newblock {\em arXiv preprint arXiv:2402.03300}, 2024.

\bibitem{hybridflow}
Guangming Sheng, Chi Zhang, Zilingfeng Ye, Xibin Wu, Wang Zhang, Ru~Zhang, Yanghua Peng, Haibin Lin, and Chuan Wu.
\newblock {HybridFlow}: A flexible and efficient {RLHF} framework.
\newblock In {\em Proceedings of the Twentieth European Conference on Computer Systems}, pages 1279--1297. ACM, 2025.

\bibitem{epdserve}
Gursimran Singh, Xinglu Wang, Yifan Hu, Timothy Tin~Long Yu, Linzi Xing, Wei Jiang, Zhefeng Wang, Bai Xiaolong, Yi~Li, Ying Xiong, Yong Zhang, and Zhenan Fan.
\newblock Efficiently serving large multimodal models using {EPD} disaggregation.
\newblock In {\em Proceedings of the 42nd International Conference on Machine Learning}, volume 267 of {\em Proceedings of Machine Learning Research}, pages 55740--55756. PMLR, 2025.

\bibitem{preble}
Vikranth Srivatsa, Zijian He, Reyna Abhyankar, Dongming Li, and Yiying Zhang.
\newblock {Preble}: Efficient distributed prompt scheduling for {LLM} serving.
\newblock In {\em International Conference on Learning Representations}, 2025.

\bibitem{dpoprefix}
Franklin Wang and Sumanth Hegde.
\newblock Accelerating direct preference optimization with prefix sharing.
\newblock In {\em NeurIPS 2024 Workshop on Fine-Tuning in Machine Learning}, 2024.

\bibitem{treetraining}
Jinghui Wang, Shaojie Wang, Can Tang, Yinghan Cui, Xuxing Chen, Xiaojiang Zhang, Chao Wang, and Haotian Zhang.
\newblock Tree training: Efficient {LLM} training on tree-structured trajectories.
\newblock In {\em Advances in Neural Information Processing Systems (NeurIPS)}, 2026.
\newblock Accepted paper; to appear.

\bibitem{deepseekv4}
Anyi Xu, Bangcai Lin, Bing Xue, Bingxuan Wang, Bingzheng Xu, Bochao Wu, Bowei Zhang, Chaofan Lin, Chen Dong, Chenchen Ling, et~al.
\newblock {DeepSeek-V4}: Towards highly efficient million-token context intelligence.
\newblock {\em arXiv preprint arXiv:2606.19348}, 2026.

\bibitem{psrl}
Mianjie Yu, Zizhao Mo, Huanyu Qu, Zhirong Qian, Huanle Xu, Cen Li, Zifeng Zhao, Zhi Zhou, Jinhua Zhou, Jun Xie, and Chengzhong Xu.
\newblock {psRL}: Efficient training for agentic {AI} via training-time prefix sharing.
\newblock {\em arXiv preprint arXiv:2608.25683}, 2026.

\bibitem{arealdta}
Jiarui Zhang, Yuchen Yang, Ran Yan, Zhiyu Mei, Liyuan Zhang, Daifeng Li, Wei Fu, Jiaxuan Gao, Shusheng Xu, Yi~Wu, and Binhang Yuan.
\newblock {AReaL-DTA}: Dynamic tree attention for efficient reinforcement learning of large language models.
\newblock In {\em Proceedings of the 43rd International Conference on Machine Learning}, volume 306 of {\em Proceedings of Machine Learning Research}, pages 159938--159953. PMLR, 2026.

\bibitem{gspo}
Chujie Zheng, Shixuan Liu, Mingze Li, Xiong-Hui Chen, Bowen Yu, Chang Gao, Kai Dang, Yuqiong Liu, Rui Men, An~Yang, Jingren Zhou, and Junyang Lin.
\newblock Group sequence policy optimization.
\newblock {\em arXiv preprint arXiv:2507.18071}, 2025.

\bibitem{sglang}
Lianmin Zheng, Liangsheng Yin, Zhiqiang Xie, Chuyue Sun, Jeff Huang, Cody~Hao Yu, Shiyi Cao, Christos Kozyrakis, Ion Stoica, Joseph~E. Gonzalez, Clark Barrett, and Ying Sheng.
\newblock {SGLang}: Efficient execution of structured language model programs.
\newblock In {\em Advances in Neural Information Processing Systems}, volume~37, pages 62557--62583. Curran Associates, Inc., 2024.

\end{thebibliography}

\end{document}